\documentclass{article} % For LaTeX2e
\usepackage{iclr2027_conference,times}
\usepackage{float}

\usepackage{amsmath,amsfonts,bm}

\def\eqref#1{equation~\ref{#1}}
\def\1{\bm{1}}

\DeclareMathAlphabet{\mathsfit}{\encodingdefault}{\sfdefault}{m}{sl}
\SetMathAlphabet{\mathsfit}{bold}{\encodingdefault}{\sfdefault}{bx}{n}

\usepackage{xcolor}
\usepackage{algorithm}
\usepackage{algpseudocode}
\newcommand{\hyy}[1]{\textcolor{black}{#1}}
\usepackage{hyperref}
\hypersetup{hidelinks}
\usepackage{url}
\usepackage{graphicx}
\usepackage{subcaption}
\usepackage{booktabs}
\usepackage{multirow}
\usepackage[table]{xcolor} \usepackage{booktabs}
\usepackage{multirow}
\usepackage{adjustbox}
\definecolor{highlight}{RGB}{255,239,153} % yellow
\definecolor{ourblue}{RGB}{247,234,251}
\definecolor{sectiongray}{RGB}{220,220,220}
\definecolor{ourred}{RGB}{0,0,0} 

\usepackage[most]{tcolorbox}
\newtcolorbox{promptbox}[1][]{
    colback=gray!8,
    colframe=black!65,
    boxrule=0.6pt,
    arc=2mm,
    left=2.5mm,
    right=2.5mm,
    top=2mm,
    bottom=2mm,
    fontupper=\small,
    breakable,
    #1
}

\title{VAR: Mining Visual Anchors from Vision Encoders for Entity Retrieval in Knowledge-Based Visual Question Answering}

\author{
\textbf{Yuantian Zhu}$^{1,2}$,
\textbf{Wenxuan Guo}$^{1,2}$,
\textbf{Yuyang Hong}$^{1,2}$,
\textbf{Zeyu Lei}$^{3}$,
\textbf{Jiaqi Gu}$^{4}$, \\
\textbf{Lubin Fan}$^{4}$,
\textbf{Ruiqi Liu}$^{1,2}$,
\textbf{Zeyu Zhang}$^{2}$,
\textbf{Lubin Weng}$^{2}$\thanks{Corresponding author.},
\textbf{Shiming Xiang}$^{1,2}$\footnotemark[1]
\\[0.5em]
$^{1}$School of Artificial Intelligence, University of Chinese Academy of Sciences \\
$^{2}$Institute of Automation, Chinese Academy of Sciences \\
$^{3}$Xi'an Jiaotong University \\
$^{4}$Alibaba Group
}

\iclrfinalcopy % Uncomment for camera-ready version, but NOT for submission.
\begin{document}

\maketitle

\begin{abstract}
\hyy{In Knowledge-Based Visual Question Answering (KB-VQA), correct answer generation relies on the evidence contained in the retrieved gold document. Therefore, accurately retrieving the
gold document is critical. This requires matching the question to entities in the knowledge base. However, standard vision encoders often underemphasize subtle, entity-discriminative cues, entangling them with irrelevant background noise in the final global representation. While recent methods address this via query-side region cropping or knowledge-base-side captioning, they either rely on brittle explicit region selection or incur substantial preprocessing overhead. Moreover, existing verification strategies often rely on binary relevance decisions, discarding the relative strength of visual
support among candidates. In this paper, we reveal an overlooked phenomenon: fine-grained, entity-discriminative semantics already persist in high-level token representations, merely underexpressed during global aggregation. We conceptualize these compact, retrieval-critical token subsets as \textbf{Visual Anchors}. Based on this insight, we propose \textbf{VAR} (\textbf{V}isual \textbf{A}nchors for Entity \textbf{R}etrieval), a fine-grained entity retrieval framework. VAR first mines visual anchors and uses them to guide \texttt{[CLS]}
updates through the remaining frozen encoder layers, strengthening
their contribution to the retrieval representation without pixel-space
region extraction or knowledge-base index reconstruction. To further improve gold-document ranking, VAR leverages concise visual-attribute descriptions from Top-ranked candidates. Beyond binary verification, VAR uses a VLM calibrator to estimate continuous visual support and trains a lightweight gate to jointly calibrate the relative visual support of a candidate set against their retrieval confidence for Top-1 document correction. Extensive experiments demonstrate that VAR achieves state-of-the-art performance on E-VQA, InfoSeek, and OK-VQA, showing the effectiveness and efficiency of our method. Code is available at \url{https://github.com/zhuyuantian/VAR}}
% Knowledge-based visual question answering (KB-VQA) relies on retrieving the correct knowledge source for the entity referred to in an image. However, pretrained vision encoders often emphasize coarse semantic similarity while underrepresenting the fine-grained cues required to distinguish visually similar entities. We observe that such discriminative information is not necessarily lost, but can remain encoded in high-level visual tokens. We refer to groups of these retrieval-relevant tokens as \textbf{Visual Anchors}.
% Based on this observation, we propose \textbf{MAVER}, \textbf{M}ining Visual \textbf{A}nchors from \textbf{V}ision \textbf{E}ncoder for Entity \textbf{R}etrieval. MAVER consists of two components: (1) \textbf{Visual Anchor Mining (VAM)}: VAM selects spatially coherent high-level token groups and re-encodes them to strengthen their contribution to the retrieval \texttt{[CLS]} representation. (2) \textbf{Description-Grounded Evidence Calibration (DEC)}: DEC exploits visual-attribute descriptions as candidate-side evidence to alleviate the query--knowledge-base granularity mismatch. It preserves continuous visual-support strength and calibrates it with the original retrieval confidence through a lightweight gate for robust Top-1 candidate correction.
% Experiments on InfoSeek, E-VQA, and OK-VQA show consistent improvements in both article retrieval and end-to-end answer accuracy, achieving state-of-the-art performance. Code will be released upon acceptance.
\end{abstract}

\section{Introduction}
%视觉语言模型在视觉问答任务上展现了remarkble的能力，然而由于模型的训练往往以静态形式进行，导致模型无法处理高时效性的问题。因此，knowledge-based VQA (KB-VQA)任务通过检索外部知识to answer fine-grained or specialized questions~\cite{evqa,infoseek}. 具体而言，在检索部分现有方法commonly encode query and knowledge-base images with pretrained vision encoders and retrieve entities according to representation similarity Yan &
% Xie (2024b); Lin et al. (2024); Yang et al. (2025b). 
\hyy{Vision-Language Models (VLMs) have demonstrated remarkable capabilities in Visual Question Answering (VQA) tasks. However, due to the static nature of their training, these models struggle to address highly time-sensitive questions. To address this limitation, Knowledge-Based VQA (KB-VQA) has been proposed to answer fine-grained or specialized questions by retrieving external knowledge~\citep{evqa,infoseek}. Specifically, in the retrieval phase, existing methods encode both query and knowledge-base images using pretrained vision encoders and retrieve entities based on representation similarity~\citep{echosight,lin2024preflmr,omgm}.
% Standard visual question answering (VQA) focuses on questions answerable from directly observable image content~\cite{antol2015vqa}, while knowledge-based VQA (KB-VQA) requires retrieving external knowledge to answer fine-grained or specialized questions~\cite{evqa,infoseek}.
% A key prerequisite is correctly identifying the visual entity referred to by the question~\cite{infoseek}. Existing methods commonly encode query and knowledge-base images with pretrained vision encoders and retrieve entities according to representation similarity~\cite{echosight,lin2024preflmr,omgm}.
However, since CLIP-based encoders are primarily trained for vision--language alignment~\citep{clip}, their global representations may underemphasize subtle cues required for entity-level discrimination~\citep{eyeswideshut}. During this process, background context becomes entangled with the entities within the learned representations, thus introducing irrelevant noise that compromises retrieval precision.}
%在此过程中，背景信息会随着实体一起被引入表征，产生噪声信息，从而影响检索的精确度。
%为了解决该问题，一些工作通过对图像信息进行预处理以获得更精确的视觉证据。然而，据我们所观察，在高层表征中已经具有区分实体的细粒度表征。

\hyy{To address this issue, recent works seek finer-grained visual evidence for retrieval through two main strategies. On the query side, methods~\citep{llmra,regionr1} crop question-relevant regions, construct multi-scale views, or re-encode local patches to suppress the irrelevant context. On the knowledge-base side, approaches~\citep{deng2025muka,omgm,meng2025evdclip} enrich candidate representations with detailed captions or refined visual features. Nevertheless, we contend that fine-grained representations capable of distinguishing entities are already embedded within higher-level feature spaces.}
% Recent work addresses this issue by introducing finer-grained visual evidence. Some methods crop question-relevant regions, construct multi-scale views, or re-encode local content~\cite{llmra,regionr1}; others enrich the knowledge-base side with detailed image caption generation or refined visual representations~\cite{deng2025muka,omgm,meng2025evdclip}. While effective, these approaches either depend on explicit region or view selection, whose quality directly affects retrieval, or require substantial additional processing of the knowledge base. 
%为了验证该猜想，我们对clip之后的表征进行了可视化分析。由于visual anchors已通过前置编码器层融合了上下文信息，这使我们能够在重组检索表征时，保留现有的全局语义结构。 为了进一步对齐visual anchors，我们进一步通过视觉描述补充知识库中的实体语义信息以 

\hyy{To validate this hypothesis, we conduct an analysis of the representations extracted by CLIP. Our analysis reveals that useful entity-discriminative evidence for retrieval already persists in the encoder yet insufficiently expressed by the default global readout. We conceptualize these compact, highly discriminative, and retrieval-critical token subsets in the high-level embedding space as \textbf{Visual Anchors}. Given that Visual Anchors aggregate high-level semantic information that has already been contextualized by the encoder, the reconstructed retrieval representation preserves the inherent global semantic structure.}

Query-side enhancement, however, may still leave ambiguity among
top-ranked candidates. Passing knowledge from competing entities to
the answer generator can introduce conflicting evidence and degrade
reasoning~\citep{ccvqa}.
Existing methods~\citep{mr2ag,reflectiva} perform evidence verification
by learning passage-level binary relevance labels (e.g.,\texttt{[REL]/[NOREL]}) to filter or re-rank retrieved knowledge.
Such answer-oriented verification mainly assesses whether individual
passages support answering the question, but does not establish whether the source document corresponds to the depicted entity. More importantly, pointwise
binary decisions do not directly optimize cross-candidate ranking and
discard differences in support strength among candidates.
This motivates us to focus comparison and
calibration of continuous visual support among candidate set for Top-1 document selection.

% However, query-side enhancement alone creates an \emph{evidence-granularity asymmetry}: the query becomes more discriminative, while the pre-indexed knowledge-base representation remains coarse. Fortunately, many entity pages already contain concise visual-attribute sections, which can provide inexpensive candidate-side evidence without additional VLM generation. Prior KB-VQA methods often formulate evidence verification as binary relevance prediction, e.g., using \texttt{[REL]/[NOREL]} tokens~\cite{mr2ag,reflectiva,mmkbrag}. 
% For visual-side candidate verification, however, such hard decisions discard \emph{how strongly} one candidate is supported relative to another. This continuous support should further be balanced against the original retrieval confidence.

Based on the above considerations, we propose \hyy{\textbf{VAR} (\textbf{V}isual \textbf{A}nchors for Entity \textbf{R}etrieval)}, a fine-grained entity retrieval framework for KB-VQA. VAR consists of two stages: \textbf{Visual Anchor Mining (VAM)} and \textbf{Description-Grounded Evidence Calibration (DEC)}. \textbf{For retrieval}, VAM mines spatially coherent visual anchors from high-level token representations and uses them to guide \texttt{[CLS]} updates through the remaining frozen encoder layers, strengthening their contribution to the retrieval representation. \textbf{For the retrieval content, }DEC extracts visual-attribute descriptions from a set of high-ranked candidate pages and uses a VLM calibrator to verify whether the candidates correspond to the depicted target entity. The support--reject logit difference is retained as a continuous visual-support signal. A lightweight gate jointly calibrates relative visual support and retrieval confidence with respect to the front-end winner to select the final Top-1 document. Our main contributions are summarized as follows:

\begin{itemize}
\item An overlooked phenomenon in KB-VQA retrieval is identified: entity-discriminative information can persist in high-level vision tokens yet be unexpressed in the final global embedding. We conceptualize these compact, highly discriminative, retrieval-relevant token groups as \textbf{Visual Anchors}.
\item We propose \textbf{VAR}, which mines visual anchors with a lightweight selector and uses them to guide \texttt{[CLS]} updates through the remaining frozen encoder layers, without pixel-space region extraction or knowledge-base index reconstruction.
\item We exploit visual-attribute descriptions to verify whether candidate documents correspond to the depicted target entity. A lightweight gate jointly calibrates continuous visual support and front-end retrieval
confidence among a candidate set for robust Top-1 document correction.
\item Extensive experiments demonstrate state-of-the-art performance of our method on E-VQA, InfoSeek, and OK-VQA.
\end{itemize}
\section{Related Work}
\subsection{Knowledge-Based Visual Question Answering}
Knowledge-Based Visual Question Answering (KB-VQA) requires external
factual or commonsense knowledge beyond the visual content of the
image~\citep{fvqa,okvqa,groundthenrank,ma2026identifying}.
Early approaches integrate symbolic and implicit knowledge~\citep{krisp},
formulate KB-VQA as retrieval followed by answer prediction~\citep{vrreader},
or introduce entity-focused retrieval~\citep{enfore}.
More recent encyclopedic pipelines explore hierarchical
retrieval~\citep{wikillava}, multimodal reranking~\citep{echosight},
retrieval refinement~\citep{wikiprf}, and relevance-aware
reflection~\citep{mr2ag,reflectiva}.
Despite this progress, fine-grained entity retrieval remains challenging
when global visual representations underemphasize subtle
entity-discriminative cues.

\subsection{Fine-Grained Visual Evidence Acquisition and Retrieval Refinement}
Fine-grained visual evidence is essential for distinguishing visually
similar entities associated with different knowledge sources. 
REVIVE~\citep{revive} incorporates object-region features, while
QACap~\citep{qacap} generates question-aware visual descriptions.
Eyes Wide Shut?~\citep{eyeswideshut} further reveals the limitations of
CLIP-style global representations in preserving discriminative visual details.
More recent methods explicitly localize or enhance retrieval-relevant
visual evidence: Visual Perception Tokens~\citep{visualperceptiontoken}
performs selective visual perception, Region-R1~\citep{regionr1}
adopts question-conditioned region cropping, and
OMGM~\citep{omgm} and KBMR~\citep{kbmr} exploit multi-granularity
or entity-aligned representations.
These approaches primarily acquire fine-grained evidence through
pixel-space localization or external representation enhancement.
In contrast, \textbf{VAR} mines \textbf{Visual Anchors} from
contextualized high-level tokens and uses them to guide
\texttt{[CLS]} updates through the remaining frozen encoder layers,
without pixel-space region extraction or knowledge-base index
reconstruction.
\section{Observation: Visual Anchors in Vision Encoders}
\label{sec:visual_anchor_observation}
\begin{figure*}[t]
\centering

% ---------------- Left: qualitative case ----------------
\begin{minipage}[t]{0.58\textwidth}
    \vspace{0pt}
    \centering

    \includegraphics[width=\linewidth]{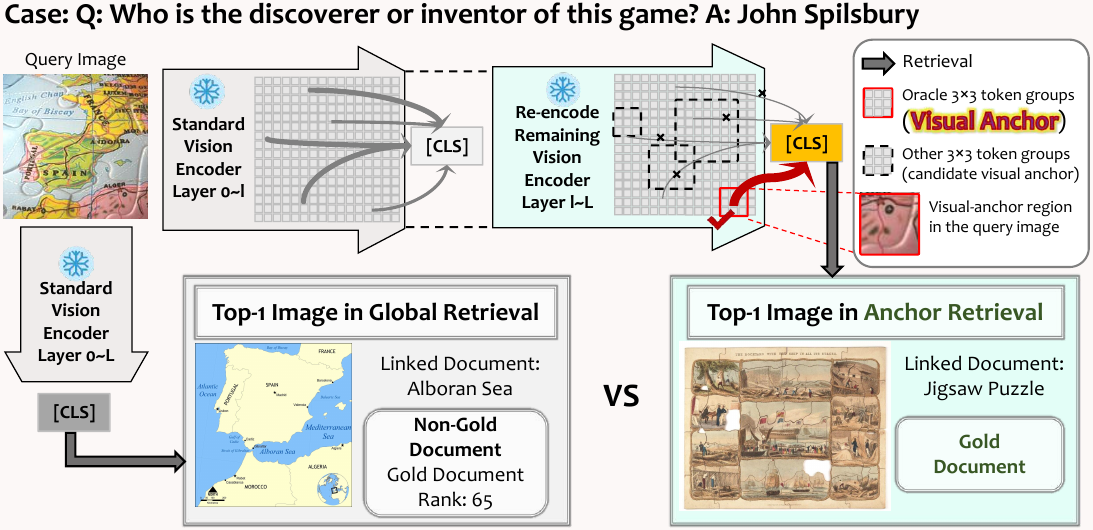}

    \caption{A representative Visual Anchor that promotes the gold document from Rank~65 to Rank~1.}

    \label{fig:visual_anchor_case}
\end{minipage}
\hfill
% ---------------- Right: quantitative analysis ----------------
\begin{minipage}[t]{0.40\textwidth}
    \vspace{0pt}
    \centering

    \captionof{table}{
    \textbf{Oracle retrieval performance across token-group scales on InfoSeek.}
    $\Delta$R@1 is relative to the global representation.
    }
    \label{tab:visual_anchor_observation}

    \scriptsize
    \setlength{\tabcolsep}{3.5pt}
    \renewcommand{\arraystretch}{0.95}

    \resizebox{\linewidth}{!}{%
    \begin{tabular}{ccccc}
        \toprule
        \textbf{Token Scale}
        & \textbf{R@1}
        & \textbf{R@5}
        & \textbf{R@10}
        & $\boldsymbol{\Delta}$\textbf{R@1} \\
        \midrule

        3$\times$3
        & \textbf{61.4}
        & \textbf{76.6}
        & \textbf{81.9}
        & \textbf{+22.3} \\

        5$\times$5
        & 54.2
        & 72.8
        & 78.7
        & +15.1 \\

        7$\times$7
        & 49.5
        & 70.4
        & 76.7
        & +10.4 \\

        9$\times$9
        & 46.6
        & 68.5
        & 74.8
        & +7.5 \\

        12$\times$12
        & 42.3
        & 65.3
        & 72.7
        & +3.2 \\

        \midrule
        Global (16$\times$16)
        & 39.1
        & 63.6
        & 70.2
        & -- \\

        \bottomrule
    \end{tabular}%
    }

\end{minipage}

\end{figure*}
In this section, we investigate whether retrieval-discriminative evidence is
already encoded in high-level vision tokens but underrepresented in the final
global representation.
To examine this hypothesis, at a high encoder layer, patch token states from the natural forward
pass are replayed through the remaining frozen blocks while updating only the retrieval \texttt{[CLS]} token.
During replay, its patch-attention mass is concentrated on one spatially
coherent token group, allowing us to examine how different internal visual evidence affects the final retrieval representation.
As shown in Figure~\ref{fig:visual_anchor_case}, the original global
representation is dominated by map-related semantics and ranks the gold
document \textbf{Jigsaw puzzle} at Rank~65.
Conditioning \texttt{[CLS]} on a token group covering the puzzle-piece
boundaries instead promotes the gold document to Rank~1.
This example suggests that entity-discriminative evidence can already persist in high-level tokens, yet receive insufficient emphasis
in the default global readout.

To assess the prevalence of this phenomenon, we conduct an Oracle study on
1K randomly sampled InfoSeek examples. Across all token-group scales, we keep the candidate locations fixed and vary
only the spatial extent of each group.
For each scale, the Oracle selects the candidate that ranks the gold document
highest. As shown in Table~\ref{tab:visual_anchor_observation}, 3$\times$3 groups improve R@1 from 39.1\% to 61.4\%, while performance decreases steadily as the group size increases, reaching 42.3\% at 12$\times$12. These results indicate that retrieval-discriminative evidence is often concentrated in compact spatial supports. We refer to such compact, highly discriminative, and retrieval-relevant token groups in the high-level embedding space as \textbf{Visual Anchors}. These observations motivate VAR to mine and reorganize such internal evidence for fine-grained entity retrieval.
\section{Method}
\label{sec:method}

\subsection{Overview}
\label{sec:method_overview}
In the KB-VQA setting, given a query image $I$ and a question $Q$, the model retrieves external
knowledge from a large-scale collection of entity documents $\{D_i\}$
and associated reference images $\{I_i\}$. Motivated by Section~\ref{sec:visual_anchor_observation}, we propose Visual Anchors for Entity Retrieval (VAR), consisting of two stages.
(1) Visual Anchor Mining (VAM) selects visual anchors from
high-level tokens of the frozen vision encoder, constructs
anchor-conditioned queries, and aggregates multi-anchor retrieval
evidence to rank candidate documents.
(2) Description-Grounded Evidence Calibration (DEC) uses a VLM
calibrator to assess candidate visual descriptions against the query
image. A lightweight gate then combines the continuous support--reject
margins with front-end retrieval confidence to refine the Top-1 decision.
Finally, a lightweight text section reranker selects the most relevant
sections from the final Top-1 document for answer generation.

\subsection{Visual Anchor Mining}
\label{sec:visual_anchor_mining}
\begin{figure}[htbp]
    \centering
    \includegraphics[width=1\linewidth]{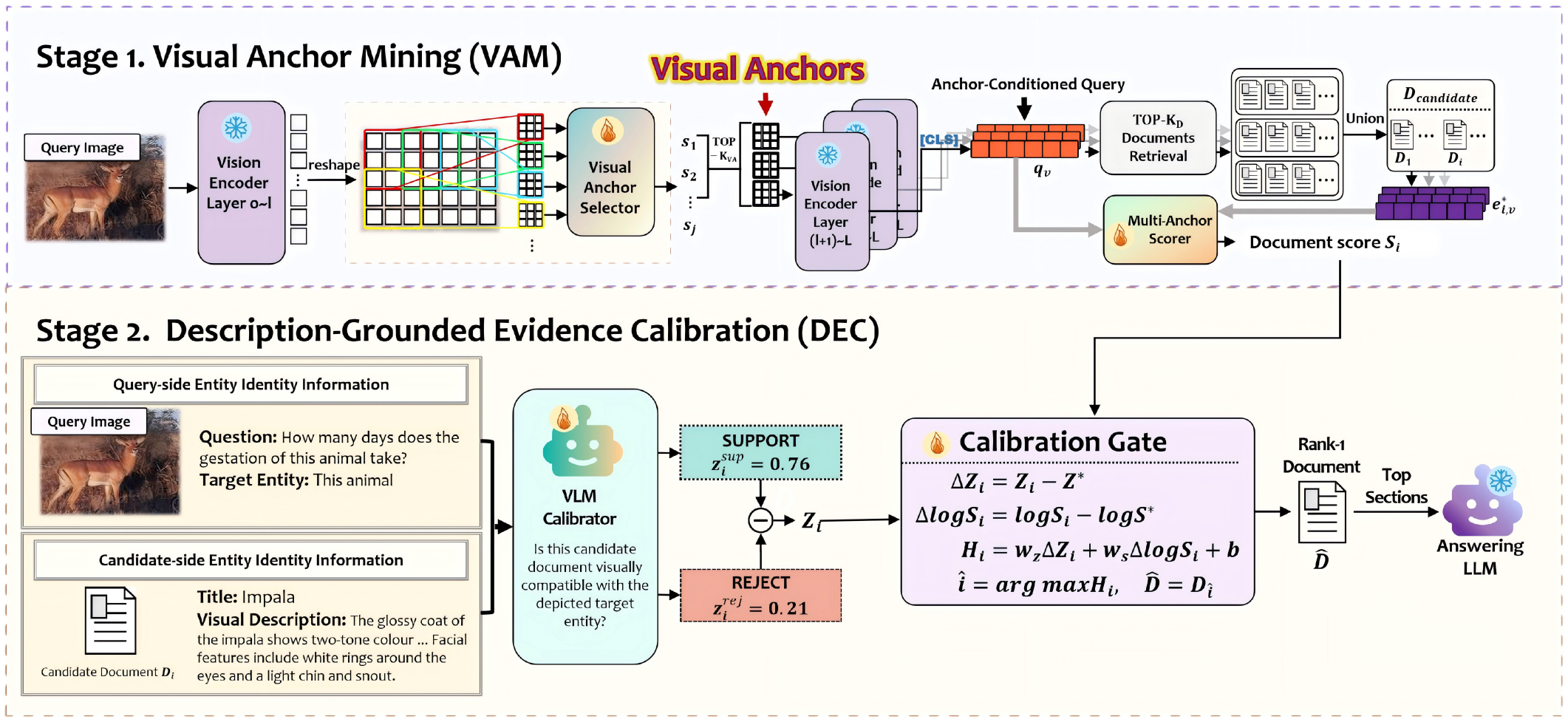}
    \caption{\textbf{Overview of VAR.} VAM mines visual anchors and aggregates anchor-conditioned retrieval evidence to rank candidate documents. DEC then combines description-grounded visual support with front-end retrieval confidence to calibrate the Top-1 decision, after which relevant sections are selected for answer generation.
    }
    \label{fig:main}
\end{figure}

In contrast to methods that extract local regions in pixel space,
Visual Anchor Mining (VAM) operates directly on high-level vision tokens. As illustrated in Figure~\ref{fig:main}, VAM first selects spatially coherent token groups as visual anchors. It then constructs
anchor-conditioned query representations for retrieval and aggregates
the resulting multi-anchor evidence to score candidate documents.

\textbf{(1) Visual Anchor Selection.}
Given a query image $I$, the first $l$ layers of the frozen vision encoder produce:
\begin{equation}
    c, X = f_{\mathrm{body}}(I),
    \label{eq:f_body}
\end{equation}
where $c\in\mathbb{R}^{d}$ is the class token and
$X=[x_1,\ldots,x_N]\in\mathbb{R}^{N\times d}$ denotes the high-level patch tokens. To capture spatially coherent visual semantics, we define $J$ rectangular
regions $\{B_j\}_{j=1}^{J}$ on the token grid, each inducing a spatially
coherent token group
\begin{equation}
    G_j
    =
    \left\{
        x_p \in X
        \mid
        (u_p,v_p)\in B_j
    \right\},
    \qquad
    G_j\subseteq X.
    \label{eq:anchor_group}
\end{equation}
where $(u_p,v_p)$ denotes the grid coordinate of token $x_p$. Each $G_j$ therefore forms a candidate visual anchor composed of neighboring high-level tokens.

To estimate the retrieval utility of each candidate visual anchor, we
project the high-level patch tokens into a common feature space and extract
the tokens within $G_j$:
\begin{align}
    \bar{X}&=W_X(X), \quad\quad
    F_j= \left[\bar{X}\right]_{G_j},\nonumber\\
    F'_j&=\rho_1\!\left(\mathcal{C}_{\mathrm{in}}(F_j)\right),
    F''_j
    =
    F'_j+
    \rho_2\!\left(\mathcal{C}_{\mathrm{loc}}(F'_j)\right),
    \nonumber\\
    s_j
    &=
    \operatorname{MLP}\!\left(
        \operatorname{AvgPool}
        \bigl(\rho_3(\mathcal{C}_{\mathrm{out}}(F''_j))\bigr)
    \right),
    \label{eq:selection_score}
\end{align}
where $W_X$ denotes the linear projection. $\mathcal{C}_{\mathrm{in}}$ and $\mathcal{C}_{\mathrm{out}}$ are
1$\times$1 convolutions for channel projection, and
$\mathcal{C}_{\mathrm{loc}}$ is a 3$\times$3 convolution that captures
interactions among neighboring tokens. $\rho_1$, $\rho_2$, and $\rho_3$
denote normalization--activation blocks. The resulting score $s_j$ measures
the retrieval utility of candidate visual anchor $G_j$.
Since a single anchor may capture only one discriminative aspect of an
entity, we retain Top-$\text{K}_{\mathrm{VA}}$ anchors:
\begin{equation}
    \mathcal{V}
    =
    \operatorname{Top-}{\text{K}_{\mathrm{VA}}}
    \left(\{s_j\}_{j=1}^{J}\right),
    \label{eq:anchor_selection}
\end{equation}
where $\mathcal{V}\subseteq\{1,\ldots,J\}$ contains the indices of the
selected visual anchors.

\textbf{(2) Visual-Anchor-Conditioned Retrieval and Multi-Anchor Scoring.}
The selected anchors are used to construct complementary query
representations, retrieve candidate documents, and aggregate evidence
across anchors for document ranking.

\noindent\textbullet\ \textbf{Anchor-Conditioned Query Construction.}
For each selected anchor $G_v$, $v\in\mathcal{V}$, we replay and update only
\texttt{[CLS]} through the remaining frozen encoder layers while reusing
the layer-wise patch token states cached from the natural forward pass.
At each replayed layer, let $\alpha_p$ denote the original
\texttt{[CLS]}-to-patch attention and
$\mu=\sum_{p=1}^{N}\alpha_p$ its total patch-attention mass.
We concentrate this mass on $G_v$:
\begin{equation}
    \widetilde{\alpha}_{p}^{(v)}
    =
    \begin{cases}
        \displaystyle
        \mu\,
        \frac{\alpha_p}
             {\sum_{r:\,x_r\in G_v}\alpha_r},
        & x_p\in G_v, \\[6pt]
        0,
        & x_p\notin G_v,
    \end{cases}
    \qquad
    q_v
    =
    f_{\mathrm{tail}}(c,X;\widetilde{\alpha}^{(v)}),
    \label{eq:anchor_conditioned_query}
\end{equation}
where $f_{\mathrm{tail}}$ denotes the remaining frozen encoder layers.
The normalization preserves the total patch-attention mass $\mu$ while
concentrating it on $G_v$, yielding the anchor-conditioned retrieval
representation $q_v$.

\noindent\textbullet\ \textbf{Multi-Anchor Retrieval and Scoring.}
Each anchor-conditioned query independently retrieves its
Top-$\text{K}_{D}$ documents from the fixed knowledge-base image index.
Their union forms the candidate pool:
\begin{equation}
    \mathcal{Q}
    =
    \{q_v\}_{v\in\mathcal{V}},
    \qquad
    D_{\mathrm{candidate}}
    =
    \bigcup_{q_v\in\mathcal{Q}}
    \operatorname{Top-}{\text{K}_{D}}
    \left(\operatorname{Retrieve}(q_v)\right).
    \label{eq:multiview_candidates}
\end{equation}

For each candidate document $D_i\in D_{\mathrm{candidate}}$, let $e_i$
denote the set of fixed embeddings of its associated knowledge-base
images. Under each anchor-conditioned query $q_v$, we select the
best-matching image embedding:
\begin{equation}
    e_{i,v}^{*}
    =
    \arg\max_{e\in e_i} q_v^{\top}e .
\end{equation}
\hyy{The interaction between the query and the selected image embedding
is encoded as: }
\begin{equation}
    h_{i,v}
    =
    \operatorname{LayerNormalization}\!\left(
        W_{\odot}(q_v\odot e_{i,v}^{*})
        +W_{\Delta}|q_v-e_{i,v}^{*}|
        +W_q q_v
        +W_e e_{i,v}^{*}
        +W_x x_{i,v}
    \right),
    \label{eq:multiview_interaction}
\end{equation}
where $W_{\odot}$, $W_{\Delta}$, $W_q$, $W_e$, and $W_x$ denote learnable projection. $x_{i,v}$ summarizes the retrieval information for document $D_i$
under anchor $v$. We then aggregate evidence from all selected anchors
to obtain the candidate document score:
\begin{equation}
    S_i
    =
\operatorname{softmax}_{i}\!\left(f_{\mathcal{T}}\!\left(\{h_{i,v}\}_{q_v\in\mathcal{Q}}, \gamma_i \right)
\right),
\label{eq:frontend_score}
\end{equation}
where $f_{\mathcal{T}}$ is a lightweight self-attention Transformer
and $\gamma_i$ summarizes cross-anchor retrieval information.
$\operatorname{softmax}_{i}$ returns the normalized confidence
of candidate $D_i$ over the entire candidate pool.
The features $x_{i,v}$ and $\gamma_i$ are detailed in
Appendix~\ref{sec:xy_meaning}. Ranked by $S_i$,
the Top-$\text{K}_{\mathrm{CA}}$ candidate documents are passed to DEC for subsequent calibration.

\subsection{Description-Grounded Evidence Calibration}
\label{sec:evidence_calibration}
To improve gold-document ranking, Description-Grounded Evidence Calibration (DEC) refines the Top-1
decision among the Top-$\text{K}_{\mathrm{CA}}$ candidates. Let $D^*$ denote the front-end winner with retrieval confidence
$S^*$. Rather than relying on pointwise binary relevance decisions, DEC treats $D^*$ as the reference and learns the relative preference
of each challenger by jointly calibrating their continuous visual support and retrieval
confidence.

For each candidate document $D_i$, a concise visual-attribute description $VD_i$ is extracted from visually descriptive sections identified by the document catalog. The VLM calibrator takes
the query image $I$, the target entity derived from $Q$, the title of
$D_i$, and $VD_i$ as input. The continuous visual-support signal is computed as the logit difference:
\begin{equation}
    Z_i
    =
    z_i^{\mathrm{sup}}-z_i^{\mathrm{rej}}
    =
    \log
    \frac{p_{\text{cal}}(\mathrm{sup}\mid I,Q,D_i,VD_i)}
         {p_{\text{cal}}(\mathrm{rej}\mid I,Q,D_i,VD_i)}.
    \label{eq:support_margin}
\end{equation}
where $z_i^{\mathrm{sup}}$ and $z_i^{\mathrm{rej}}$ denote the
corresponding calibrator logits. The continuous score $Z_i$ preserves differences in support strength for subsequent cross-candidate comparison.
Let $Z^*$ denote the visual-support score of $D^*$, with its calibration
score fixed as $H^*=0$. For each challenger $D_i$, we construct relative evidence with respect to $D^*$:
\begin{align}
    \Delta Z_i
    &=
    Z_i-Z^*,
    \qquad
    \Delta\log S_i
    =
    \log\frac{S_i}{S^*},
    \\
    H_i
    &=
    w_z\Delta Z_i+w_s\Delta\log S_i+b,
    \qquad
    w_z,w_s\geq0,
    \label{eq:relative_gate}
\end{align}
where $w_z$, $w_s$, and $b$ are learned gate parameters.
Among $D^*$ and all challengers, the document with the highest calibration score is selected as the
final Top-1 document $\widehat{D}$, followed by lightweight text section reranking for answer generation.
\subsection{Training Objectives}
\label{sec:acquisition_training}
VAR adopts a multi-stage training strategy with the vision encoder and knowledge-base image index frozen. Each stage uses a separately
constructed training subset and is optimized after freezing all
preceding components.

\textbf{Stage 1. Visual Anchor Selector.}
The selector is trained with complementary ranking and embedding supervision. 
Ranking targets are derived from the gold-document rank of each anchor-conditioned query over the full knowledge base. The embedding target is the most similar image associated with the gold document under the best-performing anchor. Ranking supervision uses softmax cross-entropy,
while embedding supervision uses multi-positive InfoNCE to impose a differentiable supervision signal on the anchor.

\textbf{Stage 2. Multi-Anchor Scorer.}
With the selector frozen, the second stage learns candidate-level ranking over retrieved documents, which form a listwise training group. Listwise softmax cross-entropy is used to rank the gold document above competing candidates.

\textbf{Stage 3. VLM Calibrator.}
The third stage introduces description-grounded supervision over the Top-$\text{K}_{\mathrm{CA}}$ candidates.
The gold document is labeled Support and the others are labeled Reject; if absent, all candidates are labeled Reject. The calibrator combines support--reject cross-entropy with listwise and margin objectives to strengthen support for the correct candidate.

\textbf{Stage 4. Gate.}
The gate is trained with listwise softmax cross-entropy to assign the highest calibrated score to the gold document.

Detailed objectives are provided in Appendix~\ref{sec:training_detail}.
\section{Experiments}
\subsection{Datasets and Metrics}
\hyy{VAR is evaluated on three KB-VQA benchmarks: \textbf{InfoSeek}~\citep{infoseek}, \textbf{E-VQA}~\citep{evqa}, and \textbf{OK-VQA}~\citep{okvqa}.
InfoSeek comprises 1.3M VQA pairs over 11K OVEN images; following the standard protocol, retrieval uses a 100K Wikipedia knowledge base and evaluation is performed on the full validation set.
E-VQA contains over 221K question--answer pairs from iNaturalist and Google Landmarks v2, with a WikiWeb2M-derived knowledge base of about 2M Wikipedia articles; results are reported on the official test set.
OK-VQA contains about 14K knowledge-intensive questions over COCO images, using the E-VQA Wikipedia knowledge base for retrieval. Retrieval performance is assessed via Recall@K, measuring whether the ground-truth document appears in the Top-K results. Answer accuracy follows the official metric of each benchmark: standard VQA accuracy for InfoSeek and OK-VQA, and BEM score for E-VQA.}

\subsection{Implementation Details}
\hyy{EVA-CLIP-8B serves as the frozen vision encoder, with all knowledge-base images pre-encoded and indexed by FAISS-GPU. Visual anchors are constructed from high-level tokens between the fifth-to-last and fourth-to-last Transformer layers. VAM evaluates 64 candidate 3$\times$3 token groups on a 16$\times$16 grid, selects the Top-$\text{K}_{\mathrm{VA}}$ = 8 anchors, and re-encodes them through the remaining 4 frozen layers. Each anchor-conditioned query retrieves the Top-$\text{K}_D$ = 50 documents, whose scores are integrated by a two-layer multi-anchor scorer with the frozen EchoSight~\citep{echosight} Q-Former score using a weight of 0.5. The resulting Top-$\text{K}_{\mathrm{CA}}$ = 6 candidates, comprising the original Top-1 and five challengers, are passed to DEC.}
\hyy{The visual anchor selector and multi-anchor scorer are trained on 6K and 28K examples, respectively. The VLM Calibrator uses 6K examples, followed by a 1K split for gate calibration. The calibrator is built on Qwen2.5-VL-3B-Instruct and fine-tuned with LoRA. For answer generation, a fine-tuned MiniLM selects the Top-3 question-relevant sections from the final Top-1 document. Data construction and optimization hyperparameters are detailed in the Appendix. All experiments use four NVIDIA A800-SXM4-80GB GPUs and take approximately 6 hours in total.}
%OKVQA第一行是自己测的
%分析里面要提一下和Region-R1的对比
\subsection{Main Results}
\begin{table*}[t]
\centering

\caption{\textbf{Retrieval performance on E-VQA and InfoSeek.} ``w/o Calibration'' and ``w. Calibration'' denote VAR without and with the DEC stage, respectively. $\dagger$ Metrics that remain identical w/o and w. calibration, since DEC only reranks candidates within the Top-\(\text{K}_{\mathrm{CA}}\) set. Best results are in bold.}
\label{tab:retrieval}
\footnotesize
\setlength{\tabcolsep}{12pt}
\renewcommand{\arraystretch}{1.2}

\begin{adjustbox}{max width=\linewidth}
\begin{tabular}{lcccccccc}
\toprule

\multirow{2}{*}{\textbf{Method}}
& \multicolumn{4}{c}{\textbf{E-VQA}}
& \multicolumn{4}{c}{\textbf{InfoSeek}} \\

\cmidrule(lr){2-5}
\cmidrule(lr){6-9}

&
\textbf{R@1}
& \textbf{R@5}
& \textbf{R@10}
& \textbf{R@20}
& \textbf{R@1}
& \textbf{R@5}
& \textbf{R@10}
& \textbf{R@20} \\

\midrule

% =========================================================
% Global Visual Evidence Retrieval
% =========================================================
\rowcolor{sectiongray}
\multicolumn{9}{l}{\textit{Global Visual Evidence Retrieval}} \\

CLIP I-T ~\citep{clip}
& 3.3
& 7.7
& 12.1
& 16.5
& 32.0
& 54.0
& 61.6
& 68.2 \\

Wiki-LLaVA~\citep{wikillava}
& 3.3
& --
& 9.9
& 13.2
& 36.9
& --
& 66.1
& 71.9 \\

LLM-RA~\citep{llmra}
& --
& --
& --
& --
& 47.3
& 53.8
& --
& -- \\

\midrule

% =========================================================
% Multimodal Evidence Retrieval
% =========================================================
\rowcolor{sectiongray}
\multicolumn{9}{l}{\textit{Multimodal Evidence Retrieval}} \\

mR$^{2}$AG~\citep{mr2ag}
& --
& --
& --
& --
& 38.0
& --
& 65.0
& 71.0 \\

ReflectiVA~\citep{reflectiva}
& 15.6
& 36.1
& --
& 49.8
& 56.1
& 77.6
& --
& 86.4 \\

EchoSight~\citep{echosight}
& 36.5
& 47.9
& 48.8
& 48.8
& 53.2
& 74.0
& 77.4
& 77.9 \\

Wiki-R1~\citep{wikir1}
& 16.7
& 41.0
& 44.8
& 47.5
& 46.9
& 67.1
& 72.9
& 77.2 \\

KBMR~\citep{kbmr}
& 24.7
& 48.7
& 52.4
& 55.0
& 60.3
& 74.7
& 79.6
& 84.4 \\

\midrule

% =========================================================
% Fine-Grained Visual Evidence Retrieval
% =========================================================
\rowcolor{sectiongray}
\multicolumn{9}{l}{\textit{Fine-Grained Visual Evidence Retrieval}} \\

OMGM~\citep{omgm}
& 42.8
& 55.7
& 58.1
& 58.7
& 64.0
& 80.8
& 83.6
& 84.8 \\

Region-R1~\citep{regionr1}
& 44.7
& 48.2
& 49.9
& 50.8
& 66.5
& 78.2
& 80.2
& 81.7 \\

\midrule
\rowcolor{ourblue}
\textbf{VAR (Ours)}\textit{\space w/o Calibration}
& 42.0
& 61.1 
& \textbf{67.8 }
& \textbf{69.9} 
& 61.2
& 80.7 
& \textbf{84.4} 
& \textbf{87.5}\\

\rowcolor{ourblue}
\textbf{VAR (Ours)}\textit{\space w. Calibration }($\text{K}_\text{CA}$=6)
& \textbf{45.6}
& \textbf{61.4}
& \textbf{67.8}$\dagger$
& \textbf{69.9}$\dagger$
& \textbf{68.5}
& \textbf{80.9}
& \textbf{84.4}$\dagger$
& \textbf{87.5}$\dagger$\\

\bottomrule
\end{tabular}%
\end{adjustbox}

\end{table*}

\begin{table*}[t]
\centering
\caption{\textbf{Answer accuracy comparison on E-VQA and InfoSeek.} Gen. FT indicates task-specific fine-tuning of the answer generator. Best results are in bold.}

 %Wiki-PRF is evaluated end-to-end due to its coupled processing--retrieval--filtering pipeline, while CC-VQA directly adopts the EchoSight retrieval pipeline; hence, both are included only for end-to-end QA comparison. KBMR (MMKB-RAG) denotes MMKB-RAG equipped with the KBMR retriever.
 
\label{tab:answer_accuracy}

\setlength{\tabcolsep}{5pt}
\renewcommand{\arraystretch}{1.2}

\begin{adjustbox}{max width=\linewidth}
\begin{tabular}{llclccccc}
\toprule
\large
\multirow{2}{*}{\textbf{Method}}
& \multirow{2}{*}{\textbf{Model}}
& \multirow{2}{*}{\textbf{Gen. FT}}
& \multirow{2}{*}{\textbf{Retriever}}
& \multicolumn{2}{c}{\textbf{E-VQA}}
& \multicolumn{3}{c}{\textbf{InfoSeek}} \\

\cmidrule(lr){5-6}
\cmidrule(lr){7-9}

&
&
&
&
\textbf{Single-Hop}
& \textbf{All}
& \textbf{Unseen-Q}
& \textbf{Unseen-E}
& \textbf{All} \\

\midrule

% =========================================================
% Zero-shot MLLMs
% =========================================================
\rowcolor{sectiongray}
\multicolumn{9}{l}{\textit{Zero-shot MLLMs}} \\

BLIP-2 ~\citep{blip2}
& Flan-T5$_{\mathrm{XL}}$
& --
& --
& 12.6
& 12.4
& 12.7
& 12.3
& 12.5 \\

GPT-4V ~\citep{gpt4v}
& --
& --
& --
& 26.9
& 28.1
& 15.0
& 13.3
& 14.6 \\

Qwen2.5-VL-7B ~\citep{qwen25vl}
& --
& --
& --
& 21.7
& 20.3
& 22.8
& 24.1
& 23.7 \\

\midrule

% =========================================================
% Retrieval-Augmented Models without Generator Fine-Tuning
% =========================================================
\rowcolor{sectiongray}
\multicolumn{9}{l}{
\textit{Retrieval-Augmented Models}}
 \\

EchoSight ~\citep{echosight}
& Mistral-7B/LLaMA-3-8B
& $\times$
& EVA-CLIP-8B
& 41.8
& -
& -
& -
& 31.3 \\

OMGM ~\citep{omgm}
& LLaMA-3-8B
& $\times$
& EVA-CLIP-8B
& 49.9
& --
& 35.3
& 33.6
& 34.4 \\

CC-VQA ~\citep{ccvqa}
& Qwen2.5-VL-7B
& $\times$
& EVA-CLIP-8B
& 41.4
& 36.1
& 44.7
& 46.1
& 45.1 \\

\midrule

ReflectiVA ~\citep{reflectiva}
& LLaMA-3.1-8B
& $\checkmark$
& EVA-CLIP-8B
& 28.0
& 29.2
& 40.4
& 39.8
& 40.1 \\

MMKB-RAG ~\citep{mmkbrag}
& Qwen2-VL-7B-Instruct
& $\checkmark$
& EVA-CLIP-8B
& 39.7
& 35.9
& 36.4
& 36.3
& 36.4 \\

KBMR(MMKB-RAG)~\citep{kbmr}
& Qwen2-VL-7B-Instruct
& $\checkmark$
& KBMR
& 47.3
& 43.1
& 45.6
& 45.7
& 45.7 \\

Wiki-PRF ~\citep{wikiprf}
& Qwen2.5-VL-7B
& $\checkmark$
& EVA-CLIP-8B
& 37.1
& 36.0
& 43.3
& 42.7
& 42.8 \\

Wiki-R1~\citep{wikir1}
& Qwen2.5-VL-7B
& $\checkmark$
& EVA-CLIP-8B + ColBERTv2
& 41.0
& 37.1
& 47.8
& 42.3
& 44.1 \\

\midrule

% =========================================================
% Ours
% =========================================================
\rowcolor{ourblue}
\textbf{VAR (Ours)}
& Qwen2.5-VL-7B-Instruct
& $\times$
& EVA-CLIP-8B
& 44.8
& 42.0
& 45.5
& 45.4
& 45.5 $^{\dagger}$\\

\rowcolor{ourblue}
\textbf{VAR (Ours)}
& LLaMA-3.1-8B-Instruct
& $\times$
& EVA-CLIP-8B
& \textbf{50.6}
& \textbf{45.4}
& 46.1
& 46.5
& 46.4 $^{\dagger}$\\

\rowcolor{ourblue}
\textbf{VAR (Ours)}
& Qwen2.5-7B-Instruct
& $\times$
& EVA-CLIP-8B
& 45.4
& 42.1
& \textbf{48.1}
& \textbf{46.6}
& \textbf{47.0} $^{\dagger}$\\

\bottomrule
\end{tabular}%
\end{adjustbox}
\vspace{3pt}
\begin{minipage}{\linewidth}
    \footnotesize
    \raggedright
    \textcolor{ourred}{$^{\dagger}$ For VAR on Infoseek, All denotes sample-averaged accuracy.
    Harmonic-mean estimates from the displayed split accuracies
    are 45.5, 46.3, and 47.3 for the three VAR rows
    from top to bottom.}
\end{minipage}
\end{table*}
\begin{table*}[t]
\centering

% ==================== Left: OK-VQA ====================
\begin{minipage}[t]{0.40\textwidth}
\vspace{0pt}
\centering

\captionof{table}{\textbf{Performance on OK-VQA. }Qw.VL. denotes Qwen2.5-VL-7B-Instruct.}
\label{tab:okvqa}

\scriptsize
\setlength{\tabcolsep}{3.2pt}
\renewcommand{\arraystretch}{1.02}

\resizebox{\linewidth}{!}{%
\begin{tabular}{lccc}
\toprule
\textbf{Method}
& \textbf{Model}
& \textbf{Gen. FT}
& \textbf{Accuracy} \\
\midrule

Qw.VL.
& Qw.VL.
& $\times$
& 60.7 \\

OMGM
& LLaMA-3-8B
& $\times$
& 66.6 \\

MMKB-RAG
& Qw.VL.
& $\checkmark$
& 65.4 \\

CC-VQA
& Qw.VL.
& $\times$
& 78.8 \\

\textbf{VAR (Ours)}
& Qw.VL.
& $\checkmark$
& \textbf{80.6} \\

\bottomrule
\end{tabular}%
}

\end{minipage}
\hfill
% ==================== Right: Ablation ====================
\begin{minipage}[t]{0.58\textwidth}
    \vspace{0pt}
    \centering

    \includegraphics[width=\linewidth]{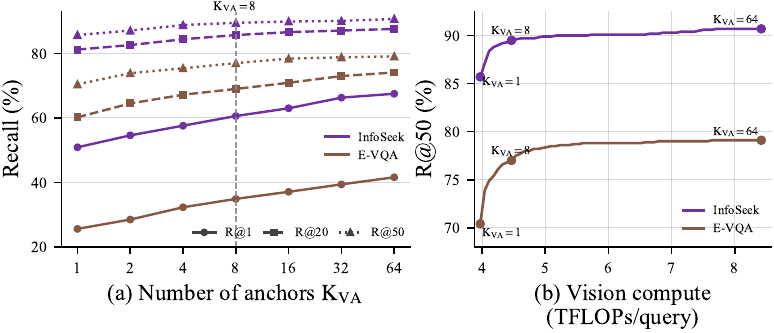}

    \captionof{figure}{
    \textbf{Visual Anchor Budget Trade-off. }
    }
    \label{fig:why8}
\end{minipage}
\end{table*}  
\textbf{Retrieval Results. }
Table~\ref{tab:retrieval} compares VAR with representative retrieval methods on E-VQA and InfoSeek. VAR achieves the best performance on both benchmarks. VAM substantially improves R@5--20, indicating that visual anchors recover gold document that is missed by the global representation rather than merely reshuffling existing candidates. DEC further lifts R@1 to 45.6 on E-VQA and 68.5 on InfoSeek, showing that DEC effectively converts the candidate coverage gained by VAM into correct Top-1 decisions by resolving ambiguity among already-retrieved entities.

\textbf{Answer Generation Results.}
Table~\ref{tab:answer_accuracy} shows that VAR achieves the best reported answer accuracy without task-specific generator fine tuning, reaching 50.6/45.4 on E-VQA and 48.1/46.6/47.0 on InfoSeek. The gains are consistent across generators, with LLaMA-3.1-8B-Instruct performing best on E-VQA and Qwen2.5-7B-Instruct on InfoSeek, indicating that VAR's retrieval improvements transfer reliably to downstream answering. Text-only LLMs outperform the VLM, likely because answering mainly relies on retrieved textual evidence. Additional visual input may be under-utilized or introduce cross-modal interference~\citep{eyeswideshut,seeingbutnotbelieving}.

On OK-VQA, we fine-tune Qwen2.5-VL-7B-Instruct on the training split to accommodate domain shift. VAR again outperforms the compared KB-VQA methods (Table~\ref{tab:okvqa}), demonstrating effectiveness
under a substantially different knowledge-intensive VQA setting.

\subsection{Ablation Study}
\textbf{Contribution of Core Components.}
\label{sec:component_ablation}
Table~\ref{tab:component_ablation} evaluates the contributions of VAM and DEC.
The baseline performs global EVA-CLIP retrieval. Adding VAM substantially improves retrieval recall on both datasets, showing that visual anchors recover complementary gold-document evidence underrepresented in the global representation. Building on VAM, DEC further improves R@1/QA by 7.3/3.9 points on InfoSeek and 3.6/4.7 points on E-VQA, demonstrating its effectiveness in correcting Top-ranked candidates and yielding the best overall performance.
%Oracle selection的短分析。已经放到附录里了
%To estimate the remaining potential of visual-anchor selection, we additionally
%select the best anchor among all 64 candidates using the correct article on
%InfoSeek. This oracle reaches 64.73 R@1, compared with 45.2 for global EVA-CLIP
%and 52.6 for learned multi-anchor retrieval. The large gap confirms that
%high-level visual anchors contain substantial discriminative information, while
%also leaving clear headroom for more accurate anchor selection.

\textbf{Generalization to Unseen Entities.}
Although VAM mines visual anchors without question guidance, it generalizes well to unseen entities. On the Unseen Entity split, VAR achieves \textbf{59.7/79.8/84.3/87.4} R@1/5/10/20, closely matching the full-set results of \textbf{61.2/80.7/84.4/87.5} in Table~\ref{tab:component_ablation}. This suggests that retrieval supervision already provides a useful signal for highlighting transferable cues without explicit question conditioning.

\textbf{Ablation on the Number of Selected Visual Anchors ($\text{K}_{\mathrm{VA}}$).}
Figure~\ref{fig:why8}(a) shows that recall increases with more anchors but gradually saturates, indicating complementary yet diminishing retrieval gains.
At R@50, Figure~\ref{fig:why8} (b) shows that Top-8 retains 98.7\%/97.4\% of All-64 performance on InfoSeek/E-VQA while reducing anchor-dependent replay computation and retrieval cache by 87.5\%. Including fixed full-image encoding, total vision-side computation decreases from 8.419 to 4.464 TFLOPs. We therefore set $\text{K}_{\mathrm{VA}}$ = 8 as the default coverage--efficiency trade-off.

\begin{figure}[t]
    \centering
    \includegraphics[width=0.6\linewidth]
    {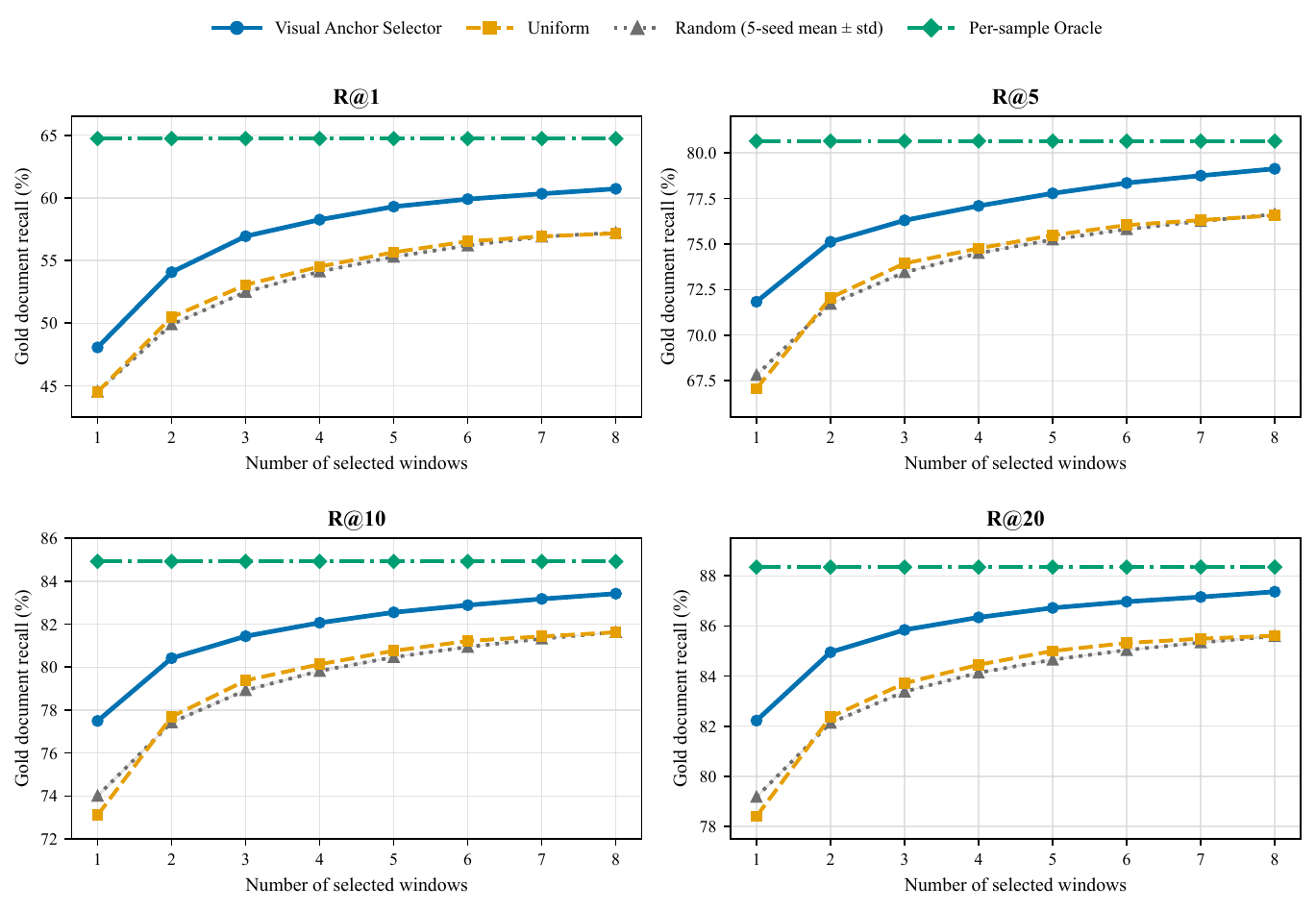}
    \caption{\textcolor{ourred}{\textbf{Performance under different anchor budgets
    on InfoSeek.}
    R@K measures whether at least one selected
    anchor-conditioned query retrieves the gold document within
    its Top-K results.
    The oracle selects the best window for each example
    by exhaustively evaluating all 64 candidates.}}
    \label{fig:selector_analysis}
\end{figure}

\textcolor{ourred}{\textbf{Effect of Visual Anchor Selector. }}
\textcolor{ourred}{We compare our Visual Anchor Selector with random and uniform
selection under matched window budgets, using an exhaustive oracle
over all 64 windows as a reference.
As shown in Figure~\ref{fig:selector_analysis}, the selector
outperforms random and uniform selection across all window budgets
and recall cutoffs. This indicates that windows differ in retrieval
value and that learned selection more consistently identifies
effective visual evidence.
Random and uniform selection also improve as more anchors are selected,
since selecting a larger fraction of the 64 candidate windows provides
more spatially conditioned retrieval attempts.
The persistent advantage of the learned selector indicates that its
gains arise not only from additional retrieval attempts but also
from selecting more informative windows.
The remaining gap between the selector and oracle indicates room
for improvement in individual anchor selection.
However, sfter Multi-Anchor Retrieval and Scoring, the final
Recall@1/5/10/20 reaches 58.4/78.7/82.9/86.4.
These results are close to the oracle coverage of
60.7/79.1/83.4/87.4 obtained across the eight individual
anchor-conditioned queries, indicating that the scorer effectively
consolidates complementary retrieval evidence from multiple windows.}

\textcolor{ourred}{\textbf{Preserving Global Structure with Local Refinement.}}
\textcolor{ourred}{We compare the Top-1 anchor-conditioned
query with other representations using Linear
CKA~\citep{kornblith2019similarity}. Full CLS denotes the original final-layer CLS.
Anchor and Non-Anchor Replayed CLS use selected anchor tokens
and their complement, respectively.
Raw Anchor Pool directly averages the selected token embeddings.
Table~\ref{tab:anchor_representation} shows that Anchor Replayed CLS
is structurally close to Full CLS but differs markedly
from Raw Anchor Pool. These results suggest that anchor replay builds on the global
structure established in earlier layers, while refining
retrieval-discriminative cues through CLS--anchor interactions
in the final layers.
}

\begin{table}[t]
    \centering
    \caption{\textbf{Component ablation of VAR.}}
    \label{tab:component_ablation}
    \small
    \setlength{\tabcolsep}{12pt}
    \scalebox{0.7}{%
        \begin{tabular}{cc|ccccc|ccccc}
        \toprule
        \multicolumn{2}{c|}{\textbf{Components}}
        & \multicolumn{5}{c|}{\textbf{InfoSeek}}
        & \multicolumn{5}{c}{\textbf{E-VQA}} \\
        \cmidrule(lr){1-2}
        \cmidrule(lr){3-7}
        \cmidrule(lr){8-12}
        
        \textbf{VAM} & \textbf{DEC}
        & \textbf{R@1} & \textbf{R@5} & \textbf{R@10} & \textbf{R@20} & \textbf{QA}
        & \textbf{R@1} & \textbf{R@5} & \textbf{R@10} & \textbf{R@20} & \textbf{QA} \\
        \midrule
        
        $\times$ & $\times$
        & 45.2 & 68.7 & 74.8 & 79.9 & 34.2
        & 14.7 & 32.8 & 42.0 & 50.4 & 23.9 \\
        
        $\checkmark$ & $\times$
        & 61.2 & 80.7 & 84.4 & 87.5 & 43.1
        & 42.0 & 61.1 & 67.8 & 69.9 & 45.9 \\
        
        $\times$ & $\checkmark$
        & 57.1 & 68.9 & 74.8 & 79.9 & 40.1
        & 23.9 & 33.8 & 42.0 & 50.4 & 31.6 \\
        
        $\checkmark$ & $\checkmark$
        & \textbf{68.5}
        & \textbf{80.9}
        & \textbf{84.4}
        & \textbf{87.5}
        & \textbf{47.0}
        & \textbf{45.6}
        & \textbf{61.4}
        & \textbf{67.8}
        & \textbf{69.9}
        & \textbf{50.6} \\
        
        \bottomrule
        \end{tabular}%
    }
\end{table}

\textbf{Effect of Relative Calibration in DEC.}
\begin{figure*}[t]
\centering
% ==================== Left: Figure ====================
\begin{minipage}[t]{0.32\textwidth}
\vspace{0pt}
\centering

\captionof{table}{\textcolor{ourred}{\textbf{Linear CKA with the anchor-conditioned query.}}}
\label{tab:anchor_representation}

\scriptsize
\setlength{\tabcolsep}{3.2pt}
\renewcommand{\arraystretch}{1.02}

\resizebox{\linewidth}{!}{%
        \begin{tabular}{lc}
            \toprule
            \textbf{Representation} & \textbf{Linear CKA} \\
            \midrule
            Full CLS               & 0.8676 \\
            Non-Anchor Replayed CLS & 0.8647 \\
            Raw Anchor Pool        & 0.0945 \\
            Anchor Replayed CLS    & 1.0000 \\
            \bottomrule
        \end{tabular}%
}

\end{minipage}
\hfill
% ==================== Right: Table ====================
\begin{minipage}[t]{0.66\textwidth}
    \vspace{0pt}
    \centering
    \captionsetup{type=table}

    \caption{\textbf{Analysis of DEC.}}
    \label{tab:continuous_logit}

    \begin{subtable}[t]{0.55\linewidth}
        \vspace{0pt}
        \centering
        \caption{\textbf{Relative Calibration Effect.}}
        \label{tab:continuous_logit_a}

        \small
        \setlength{\tabcolsep}{6pt}
        \renewcommand{\arraystretch}{1.05}

        \resizebox{\linewidth}{!}{%
        \begin{tabular}{lcc}
        \toprule
        \textbf{Method}
        & \textbf{InfoSeek R@1}
        & \textbf{E-VQA R@1 }\\
        \midrule
        Uncalibrated
        & 63.3 & 35.8 \\
        Weight-sweep fusion
        & 64.2 & 38.1 \\
        Calibrated
        & \textbf{68.5} & \textbf{45.6} \\
        \bottomrule
        \end{tabular}%
        }
    \end{subtable}%
    \hfill%
    \begin{subtable}[t]{0.43\linewidth}
        \vspace{0pt}
        \centering
        \caption{\textbf{Learned gate parameters.}}
        \label{tab:gate_params}

        \small
        \setlength{\tabcolsep}{5pt}
        \renewcommand{\arraystretch}{1.05}

        \resizebox{\linewidth}{!}{%
        \begin{tabular}{lccc}
        \toprule
        \textbf{Dataset}
        & $w_z$
        & $w_s$
        & $b$ \\
        \midrule
        InfoSeek & 0.48 & 9.69  & 0.04 \\
        E-VQA    & 1.21 & 12.70 & 0.05 \\
        \bottomrule
        \end{tabular}%
        }
    \end{subtable}

\end{minipage}

\end{figure*}
We examine whether independently estimated visual-support scores
are sufficient for Top-1 document selection.
The uncalibrated method directly ranks the Top-$\text{K}_{\mathrm{CA}}$
candidates by their support--reject margins $Z_i$.
\textcolor{ourred}{Weight-sweep Fusion normalizes $S_i$ and $Z_i$ before
weighted summation, with the fusion weight selected through
a parameter sweep on a small subset.
The optimal weights for $Z_i$ are 0.3 and 0.5 on InfoSeek and
E-VQA, respectively.
The calibrated method, corresponding to the full DEC, learns each
challenger's relative preference with respect to the front-end winner.
As shown in Table~\ref{tab:continuous_logit}(a),
direct ranking by $Z_i$ achieves 63.3/35.8 R@1 on InfoSeek/E-VQA,
while weight-sweep fusion reaches 64.2/38.1.
Relative calibration further improves R@1 to 68.5/45.6.
These results indicate that pointwise visual-support estimation
and fixed-weight score fusion do not fully resolve competition
among plausible candidates.
Learning relative preferences provides a stronger signal
for Top-1 document selection.}

Table~\ref{tab:continuous_logit}(b) further explains the learned gate.
Although $w_s>w_z$, $\Delta\log S$ has a much smaller raw scale
than $\Delta Z$, making their weighted contributions comparable.
Moreover, lower-ranked candidates typically have
$\Delta\log S_i<0$.
The retrieval term therefore penalizes these challengers,
favoring conservative Top-1 corrections supported by stronger
visual evidence.

\textbf{Case Studies.}
\label{sec:rank_change_case}
\begin{figure}
    \centering
    \includegraphics[width=1\linewidth]{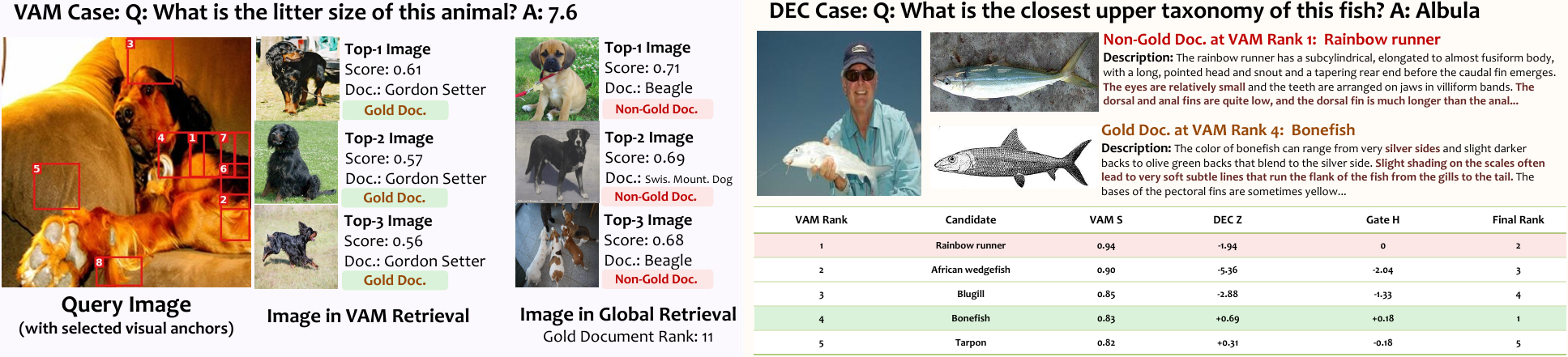}
    \caption{\textbf{Case studies of VAM and DEC.}}
    \label{fig:rank_change_case}
\end{figure}
Figure~\ref{fig:rank_change_case} illustrates the complementary roles of VAM and DEC.
In the VAM case, global retrieval confuses the \emph{Gordon Setter} with similar breeds and ranks the gold document 11th. VAM instead mines complementary anchors over the head, coat, body, and contextual regions, allowing multiple anchor-conditioned queries to consistently retrieve
evidence for the gold entity.
In the DEC case, VAM retrieves \emph{Bonefish} at Rank~4 but ranks the visually similar \emph{Rainbow runner} first. DEC assigns stronger relative continuous visual support to \emph{Bonefish}, and the gate promotes it to Rank~1.
Together, VAM improves fine-grained candidate retrieval, while DEC resolves
residual ambiguity through relative comparison among high-ranked candidates.

\section{Conclusion}
We reveal an overlooked phenomenon in KB-VQA retrieval:
entity-discriminative information can persist in high-level vision tokens
yet remain underexpressed in global retrieval embeddings.
Our \textbf{VAR} framework mines these \textbf{Visual Anchors} to guide
\texttt{[CLS]} updates through the remaining frozen encoder layers.
It further uses description-grounded continuous visual support to learn
relative preferences among high-ranked candidates, jointly calibrating
visual support and retrieval confidence for Top-1 document selection.
Experiments demonstrate state-of-the-art entity retrieval on InfoSeek
and E-VQA and answer accuracy on these benchmarks and OK-VQA.
A limitation is that anchor selection is currently not question-guided;
incorporating question semantics may enable more task-aware visual
evidence acquisition.

%\newpage
\section*{Acknowledgments}

This work was supported in part by the Changchun City--Chinese
Academy of Sciences Science and Technology Innovation Cooperation
Special Project (Project No.~24SH13) and in part by the Key Project
of the National Natural Science Foundation of China under Grant
No.~62433003.
\section*{AI use statement}
In this work, we used generative AI tools to assist with translation and code debugging during method implementation. We did not use generative AI tools to develop theoretical or conceptual frameworks, formulate mathematical claims or proofs, propose or refine hypotheses, design or provide feedback on research methodology or experiments, generate or process research data, conduct qualitative analysis, or interpret experimental results; the remaining required disclosure tasks are not applicable to this work. Additionally, we used generative AI tools to survey and summarise related literature and to assist with manuscript writing, editing, and formatting. We have reviewed all AI-assisted work: LLM-assisted code was verified and tested for correctness by three authors, and AI-assisted text was repeatedly and critically reviewed and revised. The core methodology and innovations were developed by the authors based on our own experimental observations, and the use of generative AI did not affect the scientific rigor or originality of the research. We take responsibility for the final content of this work, including text, claims, code, and artifacts produced with the aid of generative AI.

\section*{Ethics statement}
The dataset utilised in this study is primarily curated from publicly available open-source datasets. Furthermore, the interaction scenarios are strictly confined to routine daily assistance. Consequently, this work does not raise any ethical concerns.

\section*{Reproducibility statement}
To support reproducibility, we provide comprehensive details on our data sources, the data construction pipeline, model hyperparameters, and the specific prompts used throughout the process. Upon acceptance, we will release additional reproducibility resources and further refine our materials based on reviewer feedback.

\bibliography{iclr2027_conference}

@inproceedings{okvqa,
author = {Marino, Kenneth and Rastegari, Mohammad and Farhadi, Ali and Mottaghi, Roozbeh},
booktitle = {Proceedings of the IEEE/CVF Conference on Computer Vision and Pattern Recognition},
pages = {3195--3204},
title = {OK-VQA: A Visual Question Answering Benchmark Requiring External Knowledge},
year = {2019}
}

@inproceedings{evqa,
author = {Mensink, Thomas and Uijlings, Jasper and Castrejon, Lluis and Goel, Arushi and Cadar, Felipe and Zhou, Howard and Sha, Fei and Araujo, Andr{\'e} and Ferrari, Vittorio},
booktitle = {Proceedings of the IEEE/CVF International Conference on Computer Vision},
pages = {3113--3124},
title = {Encyclopedic VQA: Visual Questions About Detailed Properties of Fine-Grained Categories},
year = {2023}
}

@inproceedings{infoseek,
author = {Chen, Yang and Hu, Hexiang and Luan, Yi and Sun, Haitian and Changpinyo, Soravit and Ritter, Alan and Chang, Ming-Wei},
booktitle = {Proceedings of the 2023 Conference on Empirical Methods in Natural Language Processing},
pages = {14948--14968},
title = {Can Pre-trained Vision and Language Models Answer Visual Information-Seeking Questions?},
year = {2023}
}

@inproceedings{clip,
author = {Radford, Alec and Kim, Jong Wook and Hallacy, Chris and Ramesh, Aditya and Goh, Gabriel and Agarwal, Sandhini and Sastry, Girish and Askell, Amanda and Mishkin, Pamela and Clark, Jack and Krueger, Gretchen and Sutskever, Ilya},
booktitle = {Proceedings of the 38th International Conference on Machine Learning},
pages = {8748--8763},
title = {Learning Transferable Visual Models From Natural Language Supervision},
volume = {139},
year = {2021}
}

@inproceedings{blip2,
author = {Li, Junnan and Li, Dongxu and Savarese, Silvio and Hoi, Steven},
booktitle = {Proceedings of the 40th International Conference on Machine Learning},
pages = {19730--19742},
title = {BLIP-2: Bootstrapping Language-Image Pre-training with Frozen Image Encoders and Large Language Models},
volume = {202},
year = {2023}
}

@article{qwen25vl,
author = {Bai, Shuai and Chen, Keqin and Liu, Xuejing and Wang, Jialin and Ge, Wenbin and Song, Sibo and Dang, Kai and Wang, Peng and Wang, Shijie and Tang, Jun and others},
journal = {arXiv preprint arXiv:2502.13923},
title = {Qwen2.5-VL Technical Report},
year = {2025}
}

@misc{gpt4v,
author = {{OpenAI}},
title = {{GPT-4V(ision) System Card}},
year = {2023}
}

@inproceedings{lin2024preflmr,
author = {Lin, Weizhe and Mei, Jingbiao and Chen, Jinghong and Byrne, Bill},
booktitle = {Proceedings of the 62nd Annual Meeting of the Association for Computational Linguistics},
pages = {5294--5316},
title = {PreFLMR: Scaling Up Fine-Grained Late-Interaction Multi-modal Retrievers},
year = {2024}
}

@article{fvqa,
author = {Wang, Peng and Wu, Qi and Shen, Chunhua and Dick, Anthony and van den Hengel, Anton},
journal = {IEEE Transactions on Pattern Analysis and Machine Intelligence},
pages = {2413--2427},
title = {FVQA: Fact-Based Visual Question Answering},
volume = {40},
year = {2018}
}

@inproceedings{krisp,
author = {Marino, Kenneth and Chen, Xinlei and Parikh, Devi and Gupta, Abhinav and Rohrbach, Marcus},
booktitle = {Proceedings of the IEEE/CVF Conference on Computer Vision and Pattern Recognition},
pages = {14111--14121},
title = {KRISP: Integrating Implicit and Symbolic Knowledge for Open-Domain Knowledge-Based VQA},
year = {2021}
}

@inproceedings{vrreader,
author = {Luo, Man and Zeng, Yankai and Banerjee, Pratyay and Baral, Chitta},
booktitle = {Proceedings of the 2021 Conference on Empirical Methods in Natural Language Processing},
pages = {6417--6431},
title = {Weakly-Supervised Visual-Retriever-Reader for Knowledge-based Question Answering},
year = {2021}
}

@inproceedings{enfore,
author = {Wu, Jialin and Mooney, Raymond},
booktitle = {Proceedings of the 2022 Conference on Empirical Methods in Natural Language Processing},
pages = {8061--8072},
title = {Entity-Focused Dense Passage Retrieval for Outside-Knowledge Visual Question Answering},
year = {2022}
}

@inproceedings{revive,
author = {Lin, Yuanze and Xie, Yujia and Chen, Dongdong and Xu, Yichong and Zhu, Chenguang and Yuan, Lu},
booktitle = {Advances in Neural Information Processing Systems},
title = {REVIVE: Regional Visual Representation Matters in Knowledge-Based Visual Question Answering},
volume = {35},
year = {2022}
}

@inproceedings{wikillava,
author = {Caffagni, Davide and Cocchi, Federico and Moratelli, Nicholas and Sarto, Sara and Cornia, Marcella and Baraldi, Lorenzo and Cucchiara, Rita},
booktitle = {Proceedings of the IEEE/CVF Conference on Computer Vision and Pattern Recognition Workshops},
pages = {1818--1826},
title = {Wiki-LLaVA: Hierarchical Retrieval-Augmented Generation for Multimodal LLMs},
year = {2024}
}

@inproceedings{echosight,
author = {Yan, Yibin and Xie, Weidi},
booktitle = {Findings of the Association for Computational Linguistics: EMNLP 2024},
pages = {1538--1551},
title = {EchoSight: Advancing Visual-Language Models with Wiki Knowledge},
year = {2024}
}

@inproceedings{llmra,
author = {Jian, Pu and Yu, Donglei and Zhang, Jiajun},
booktitle = {Proceedings of the 2024 Conference on Empirical Methods in Natural Language Processing},
pages = {10939--10956},
title = {Large Language Models Know What is Key Visual Entity: An LLM-Assisted Multimodal Retrieval for VQA},
year = {2024}
}

@article{mr2ag,
author = {Zhang, Tao and Zhang, Ziqi and Ma, Zongyang and Chen, Yuxin and Qi, Zhongang and Yuan, Chunfeng and Li, Bing and Pu, Junfu and Zhao, Yuxuan and Xie, Zehua and Ma, Jin and Shan, Ying and Hu, Weiming},
journal = {IEEE Transactions on Multimedia},
title = {mR$^2$AG: Multimodal Retrieval-Reflection-Augmented Generation for Knowledge-Based VQA},
year = {2026}
}

@inproceedings{reflectiva,
author = {Cocchi, Federico and Moratelli, Nicholas and Cornia, Marcella and Baraldi, Lorenzo and Cucchiara, Rita},
booktitle = {Proceedings of the IEEE/CVF Conference on Computer Vision and Pattern Recognition},
pages = {9199--9209},
title = {Augmenting Multimodal LLMs with Self-Reflective Tokens for Knowledge-based Visual Question Answering},
year = {2025}
}

@article{mmkbrag,
author = {Ling, Zihan and Guo, Zhiyao and Huang, Yixuan and An, Yi and Xiao, Shuai and Lan, Jinsong and Zhu, Xiaoyong and Zheng, Bo},
journal = {arXiv preprint arXiv:2504.10074},
title = {MMKB-RAG: A Multi-Modal Knowledge-Based Retrieval-Augmented Generation Framework},
year = {2025}
}

@inproceedings{omgm,
author = {Yang, Wei and Fu, Jingjing and Wang, Rui and Wang, Jinyu and Song, Lei and Bian, Jiang},
booktitle = {Proceedings of the 63rd Annual Meeting of the Association for Computational Linguistics (Volume 1: Long Papers)},
pages = {24545--24563},
title = {OMGM: Orchestrate Multiple Granularities and Modalities for Efficient Multimodal Retrieval},
year = {2025}
}

@inproceedings{wikiprf,
author = {Hong, Yuyang and Gu, Jiaqi and Yang, Qi and Fan, Lubin and Wu, Yue and Wang, Ying and Ding, Kun and Xiang, Shiming and Ye, Jieping},
booktitle = {Advances in Neural Information Processing Systems},
title = {Knowledge-Based Visual Question Answer with Multimodal Processing, Retrieval and Filtering},
volume = {38},
year = {2025}
}

@inproceedings{groundthenrank,
author = {Ma, Qian and Wu, Qiong and Zhou, Zhengyi and Ma, Yao},
booktitle = {Findings of the Association for Computational Linguistics: ACL 2026},
pages = {11617--11635},
title = {Ground Then Rank: Revisiting Knowledge-Based VQA with Training-Free Entity Identification},
year = {2026}
}

@inproceedings{wikir1,
author = {Ning, Shan and Qiu, Longtian and He, Xuming},
booktitle = {International Conference on Learning Representations},
title = {Wiki-R1: Incentivizing Multimodal Reasoning for Knowledge-based VQA via Data and Sampling Curriculum},
year = {2026}
}

@inproceedings{ccvqa,
author = {Hong, Yuyang and Gu, Jiaqi and Lou, Yujin and Fan, Lubin and Yang, Qi and Wang, Ying and Ding, Kun and Wu, Yue and Xiang, Shiming and Ye, Jieping},
booktitle = {Proceedings of the IEEE/CVF Conference on Computer Vision and Pattern Recognition},
pages = {5232--5241},
title = {CC-VQA: Conflict- and Correlation-Aware Method for Mitigating Knowledge Conflict in Knowledge-Based Visual Question Answering},
year = {2026}
}

@article{kbmr,
author = {Xu, Hangrui and Wu, Zhengxian and Yu, Yunyao and Chen, Zhuohong and Cong, Rui and Deng, Xiangwen and Liu, Zhifang and Jiao, Peng and Wang, Haoqian},
journal = {arXiv preprint arXiv:2608.21450},
title = {Beyond Visual Similarity: Entity-Aligned Retrieval for Knowledge-Based Visual Question Answering},
year = {2026}
}

@misc{qkvqa,
author = {Wei Ye and Yixin Su and Yueguo Chen and Longxiang Gao and Jianjun Li and Ruixuan Li and Rui Zhang},
title = {{QKVQA}: Question-Focused Filtering for Knowledge-based {VQA}},
year = {2026}
}

@inproceedings{deng2025muka,
author = {Deng, Lianghao and Sun, Yuchong and Chen, Shizhe and Yang, Ning and Wang, Yunfeng and Song, Ruihua},
booktitle = {Proceedings of the 31st International Conference on Computational Linguistics},
pages = {9675--9686},
title = {MuKA: Multimodal Knowledge Augmented Visual Information-Seeking},
year = {2025}
}

@inproceedings{meng2025evdclip,
author = {Meng, GuangHao and He, Sunan and Wang, Jinpeng and Dai, Tao and Zhang, Letian and Zhu, Jieming and Li, Qing and Wang, Gang and Zhang, Rui and Jiang, Yong},
booktitle = {Proceedings of the AAAI Conference on Artificial Intelligence},
pages = {6126--6134},
title = {EvdCLIP: Improving Vision-Language Retrieval with Entity Visual Descriptions from Large Language Models},
volume = {39},
year = {2025}
}

@inproceedings{qacap,
author = {Yang, Zhen and Tao, Zhuo and Chen, Qi and Li, Liang and Qi, Yuankai and van den Hengel, Anton and Huang, Qingming},
booktitle = {Proceedings of the IEEE/CVF Conference on Computer Vision and Pattern Recognition},
pages = {24753--24762},
title = {Separation of Powers: On Segregating Knowledge from Observation in LLM-enabled Knowledge-based Visual Question Answering},
year = {2025}
}

@inproceedings{eyeswideshut,
author = {Tong, Shengbang and Liu, Zhuang and Zhai, Yuexiang and Ma, Yi and LeCun, Yann and Xie, Saining},
booktitle = {Proceedings of the IEEE/CVF Conference on Computer Vision and Pattern Recognition},
pages = {9568--9578},
title = {Eyes Wide Shut? Exploring the Visual Shortcomings of Multimodal LLMs},
year = {2024}
}

@inproceedings{visualperceptiontoken,
author = {Yu, Runpeng and Ma, Xinyin and Wang, Xinchao},
booktitle = {Proceedings of the IEEE/CVF International Conference on Computer Vision},
pages = {21822--21831},
title = {Auto-Controlled Image Perception in MLLMs via Visual Perception Tokens},
year = {2025}
}

@inproceedings{regionr1,
author = {Hu, Chan-Wei and Tu, Zhengzhong},
booktitle = {Findings of the Association for Computational Linguistics: ACL 2026},
pages = {10492--10505},
title = {Region-R1: Reinforcing Query-Side Region Cropping for Multi-Modal Re-Ranking},
year = {2026}
}

@inproceedings{seeingbutnotbelieving,
author = {Liu, Zhining and Chen, Ziyi and Liu, Hui and Luo, Chen and Tang, Xianfeng and Wang, Suhang and Zeng, Jingying and Dai, Zhenwei and Shi, Zhan and Wei, Tianxin and Lu, Hanqing and Dumoulin, Benoit and Tong, Hanghang},
booktitle = {International Conference on Learning Representations},
title = {Seeing but Not Believing: Probing the Disconnect Between Visual Attention and Answer Correctness in VLMs},
year = {2026}
}

@article{ma2026identifying,
author = {Ma, Qian and Rayeed, SM and Stewart, Charles V and Wu, Qiong and Ma, Yao},
journal = {arXiv preprint arXiv:2607.00159},
title = {Identifying and Resolving Pitfalls of Knowledge-Based VQA Benchmarks: Auditing, Repairing, and Augmenting},
year = {2026}
}

@inproceedings{kornblith2019similarity,
author = {Kornblith, Simon and Norouzi, Mohammad and Lee, Honglak and Hinton, Geoffrey},
booktitle = {International Conference on Machine Learning},
title = {Similarity of Neural Network Representations Revisited},
year = {2019}
}
\bibliographystyle{iclr2027_conference}

\appendix
\newpage 
This appendix provides supplementary materials and results. First, Appendix A details the prompts used in the experiments. Next, Appendix B and Appendix C present experimental details and additional experiments. Finally, Appendix D shows qualitative results.
% =========================
% Appendix
% =========================
\section{Prompts}
\label{app:prompts}

\subsection{Prompt for Description-Grounded Evidence Calibration}

\begin{promptbox}[title=\textbf{System Prompt}]
You are a visual entity compatibility verifier for Wikipedia retrieval.
Use the attached query image as the primary evidence.
The document description may contain non-visual facts, so judge only whether
it is visually compatible with the depicted target entity.
Output exactly A when the candidate document is visually supported, or B when
it is not supported.
Output one symbol and nothing else.
\end{promptbox}

\begin{promptbox}[title=\textbf{User Prompt}]
Target entity: \{target\_entity\} // Extracted from the question text using simple rules.

Candidate title: \{candidate\_title\}

Visual description: \{candidate\_visual\_description\} 

// Visual descriptions are rule-extracted from sections indicated by headings such as “Feature” or 

//“Description”; otherwise, the opening paragraph is used as a fallback.

Is this candidate document visually compatible with the depicted target entity? Decision:
\end{promptbox}

\subsection{Prompts for Answer Generation}

\begin{promptbox}[title=\textbf{System Prompt for Infoseek}]
Answer encyclopedic questions using the provided context.
Return only the concise answer.
Use numerical form for quantities, dates, or times when applicable.
\end{promptbox}

\begin{promptbox}[title=\textbf{System Prompt for E-VQA}]
Answer the encyclopedic question using the provided context.
If the question requires multiple distinct answers, return all answers
supported by the context as a comma-separated list; otherwise, return a single
concise answer.
Use numerical form for quantities, dates, or times when applicable.
Return only the answer, without explanations or numbering.
\end{promptbox}

\begin{promptbox}[title=\textbf{System Prompt for OK-VQA}]
Answer the question using the provided context.
Return only a short and concise answer, preferably a single word or phrase.
Do not provide explanations or additional text.
\end{promptbox}

\begin{promptbox}[title=\textbf{User Prompt for Infoseek/E-VQA/OK-VQA}]
Context: \{context\}

Question: \{question\}

Answer:
\end{promptbox}
\section{Experiment Details}
\subsection{Retrieval Features $x_{i,v}$ and $\gamma_i$}
\label{sec:xy_meaning}

$x_{i,v}\in\mathbb{R}^{5}$ is a per-anchor retrieval feature vector describing
the retrieval state of candidate document $D_i$ under the anchor-conditioned
representation $q_v$.

\begin{table}[h]
\centering
\small
\setlength{\tabcolsep}{5pt}
\begin{tabular}{lcl}
\toprule
\textbf{Feature} & \textbf{Dim. Index} & \textbf{Definition} \\
\midrule
Retrieval presence
& 1
& Whether $D_i$ appears in the Top-$\text{K}_D$ retrieval list under $q_v$
 \\

Reciprocal rank
& 2
& $1/r_{i,v}$ \\

Retrieval similarity
& 3
& $q_v^\top e_{i,v}^{*}$ \\

Score margin
& 4
& Difference from the Top-1 retrieval score \\

Selector confidence
& 5
& Selector probability of anchor $v$ \\
\bottomrule
\end{tabular}
\end{table}

$\gamma_i\in\mathbb{R}^{4}$ is a cross-anchor aggregation feature vector
summarizing how consistently and strongly the selected anchors support
candidate $D_i$.

\begin{table}[h]
\centering
\small
\setlength{\tabcolsep}{5pt}
\begin{tabular}{lcl}
\toprule
\textbf{Feature} & \textbf{Dim. Index} & \textbf{Definition} \\
\midrule
Retrieval frequency
& 1
& Fraction of selected anchors retrieving $D_i$ \\

Maximum retrieval score
& 2
& Highest similarity of $D_i$ across supporting anchors \\

Mean retrieval score
& 3
& Mean similarity over supporting anchors \\

Spatial support span
& 4
& Maximum distance between centers of supporting anchors \\
\bottomrule
\end{tabular}
\end{table}

\subsection{Training Objectives}
\label{sec:training_detail}

We detail the four-stage objectives introduced in
Section~\ref{sec:acquisition_training}. The vision encoder,
knowledge-base image index, and all preceding components remain
frozen in each stage.

\paragraph{Stage 1. Visual Anchor Selector.}
An offline evaluation of all candidate anchors provides the
full-corpus gold-document ranks $r_{i,j}^{\mathrm{gold}}$ of their
anchor-conditioned queries. The embedding target
$z_i^{\mathrm{gold}}$ is the fixed normalized embedding of the
gold-document image best matched by the query with the lowest
gold-document rank.

\textbf{Ranking loss.}
Given selector scores $\bm{s}_i=[s_{i,1},\ldots,s_{i,J}]$, we construct
soft ranking targets and minimize cross-entropy:
\begin{align}
    u_{i,j}
    &=
    \frac{1}{\log_2(r_{i,j}^{\mathrm{gold}}+1)},
    \qquad
    y_{i,j}
    =
    \frac{\exp(u_{i,j}/\tau_r)}
         {\sum_{k=1}^{J}\exp(u_{i,k}/\tau_r)},
    \label{eq:selector_rank_target}\\
    \mathcal{L}_{\mathrm{rank}}
    &=
    -\frac{1}{B}
    \sum_{i=1}^{B}\sum_{j=1}^{J}
    y_{i,j}\log\operatorname{softmax}(\bm{s}_i)_j,
    \label{eq:selector_rank_loss}
\end{align}
where $B$ is the global batch size.

\textbf{Embedding loss.}
To make anchor selection differentiable during training, we compute
soft anchor weights and aggregate them over each patch token:
\begin{equation}
    a_{i,j}
    =
    \frac{\exp(s_{i,j}/\tau_s)}
         {\sum_{k=1}^{J}\exp(s_{i,k}/\tau_s)},
    \qquad
    g_{i,p}
    =
    \sum_{j:\,x_{i,p}\in G_{i,j}} a_{i,j}.
    \label{eq:soft_anchor_weights}
\end{equation}
At each replayed layer, these weights modify the
\texttt{[CLS]}-to-patch attention. Only \texttt{[CLS]} is updated,
while the layer-wise patch states cached from the natural forward
pass are reused:
\begin{equation}
    \widetilde{\alpha}_{i,p}
    =
    \mu_i
    \frac{\alpha_{i,p}g_{i,p}}
         {\sum_{r=1}^{N}\alpha_{i,r}g_{i,r}},
    \qquad
    \widetilde{q}_i
    =
    \operatorname{Norm}\!\left(
        f_{\mathrm{tail}}(c_i,X_i;\widetilde{\bm{\alpha}}_i)
    \right),
    \label{eq:selector_soft_replay}
\end{equation}
where $\mu_i=\sum_{p=1}^{N}\alpha_{i,p}$ and
$\operatorname{Norm}$ denotes $\ell_2$ normalization.
This soft relaxation is used only during selector training;
inference retains the hard Top-$\text{K}_{\mathrm{VA}}$ anchors.

Let $D_i^{\mathrm{gold}}$ and $I_i^{\mathrm{gold}}$ denote the gold
document and selected supporting image. Samples sharing either
target form the positive set for multi-positive InfoNCE:
\begin{align}
    \mathcal{P}(i)
    &=
    \left\{
        k\in\{1,\ldots,B\}
        \,\middle|\,
        D_k^{\mathrm{gold}}=D_i^{\mathrm{gold}}
        \ \lor\
        I_k^{\mathrm{gold}}=I_i^{\mathrm{gold}}
    \right\},
    \label{eq:selector_positive_set}\\
    \mathcal{L}_{\mathrm{aln}}
    &=
    -\frac{1}{B}\sum_{i=1}^{B}
    \log
    \frac{
        \sum_{k\in\mathcal{P}(i)}
        \exp(\widetilde{q}_i^\top z_k^{\mathrm{gold}}/\tau_e)
    }{
        \sum_{k=1}^{B}
        \exp(\widetilde{q}_i^\top z_k^{\mathrm{gold}}/\tau_e)
    }.
    \label{eq:selector_alignment_loss}
\end{align}
The selector objective is
\begin{equation}
    \mathcal{L}_{\mathrm{selector}}
    =
    \mathcal{L}_{\mathrm{aln}}
    +
    \lambda\mathcal{L}_{\mathrm{rank}},
    \label{eq:selector_objective}
\end{equation}
where $\tau_r$, $\tau_s$, and $\tau_e$ are temperature parameters,
and $\lambda$ weights the ranking loss.

\paragraph{Stage 2. Multi-Anchor Scorer.}
The frozen selector produces candidate groups, of which those
containing the gold document are used for training.
With $S_i$ defined as the normalized candidate confidence in
Eq.~\ref{eq:frontend_score}, the listwise cross-entropy is
\begin{equation}
    \mathcal{L}_{\mathrm{M}}
    =
    -\log S^{\mathrm{gold}},
    \label{eq:multi_anchor_objective}
\end{equation}
where $S^{\mathrm{gold}}$ is the confidence assigned to the gold
document.

\paragraph{Stage 3. VLM Calibrator.}
For the Top-$\text{K}_{\mathrm{CA}}$ candidates produced by the frozen
front-end, the gold document is labeled $\mathrm{sup}$ and all
other candidates are labeled $\mathrm{rej}$.
Given candidate labels $t_i$, the classification loss is
\begin{equation}
    \mathcal{L}_{\mathrm{cls}}
    =
    -\frac{1}{\text{K}_{\mathrm{CA}}}
    \sum_{i=1}^{\text{K}_{\mathrm{CA}}}
    \log p_{\mathrm{cal}}(t_i\mid I,Q,D_i,VD_i).
    \label{eq:verifier_cls_loss}
\end{equation}
For groups containing the gold document, we additionally apply
listwise and margin losses to the support logits:
\begin{equation}
    \mathcal{L}_{\mathrm{list}}
    =
    -\log
    \frac{
        \exp(z_{\mathrm{gold}}^{\mathrm{sup}})
    }{
        \sum_{i=1}^{\text{K}_{\mathrm{CA}}}
        \exp(z_i^{\mathrm{sup}})
    },
    \qquad
    \mathcal{L}_{\mathrm{margin}}
    =
    \left[
        m-z_{\mathrm{gold}}^{\mathrm{sup}}
        +\max_{i\neq\mathrm{gold}}z_i^{\mathrm{sup}}
    \right]_{+},
    \label{eq:verifier_ranking_loss}
\end{equation}
where $z_{\mathrm{gold}}^{\mathrm{sup}}$ is the gold document's
support logit, $m>0$ is the margin, and $[x]_+=\max(x,0)$.
The combined objective is
\begin{equation}
    \mathcal{L}_{\mathrm{cal}}
    =
    \mathcal{L}_{\mathrm{cls}}
    +
    \lambda_{\mathrm{list}}\mathcal{L}_{\mathrm{list}}
    +
    \lambda_{\mathrm{margin}}\mathcal{L}_{\mathrm{margin}}.
    \label{eq:calibrator_objective}
\end{equation}
If the gold document is absent, all candidates are labeled
$\mathrm{rej}$ and only $\mathcal{L}_{\mathrm{cls}}$ is applied.

\paragraph{Stage 4. Gate.}
The gate is trained on Top-$\text{K}_{\mathrm{CA}}$ groups containing
the gold document. Let $H_i$ denote the calibration score defined in
Eq.~\ref{eq:relative_gate}, with $H_i=H^*=0$ when $D_i=D^*$.
The listwise objective is
\begin{equation}
    \mathcal{L}_{\mathrm{gate}}
    =
    -\log
    \frac{
        \exp(H_{\mathrm{gold}})
    }{
        \sum_{i=1}^{\text{K}_{\mathrm{CA}}}\exp(H_i)
    },
    \qquad
    w_z,w_s\geq0,
    \label{eq:gate_training_loss}
\end{equation}
where $H_{\mathrm{gold}}$ is the calibration score of the gold
document.

\subsection{Implementation Details}
\label{sec:implementation_details}

Table~\ref{tab:training_partition} summarizes the training subsets.
Tables~\ref{tab:selector_architecture}
and~\ref{tab:multi_anchor_architecture} detail the selector and scorer
architectures, respectively. LN and GN denote layer normalization and
group normalization.

\textbf{Stage 1: Visual Anchor Selector.}
We use AdamW with learning rate $10^{-4}$, weight decay $0.01$,
global batch size 64, gradient clipping at 1.0, and dropout 0.1.
The InfoNCE temperature is $\tau_e$ = 0.07, and the ranking-loss weight
in Eq.~\ref{eq:selector_objective} is $\lambda$ = 0.1.

\textbf{Stage 2: Multi-Anchor Scorer.}
Training uses batch size 8, weight decay $10^{-4}$,
gradient clipping at 5.0, and dropout 0.1.

\textbf{Stage 3: VLM Calibrator.}
Qwen2.5-VL-3B-Instruct is adapted using LoRA with rank $r$ = 64,
scaling parameter $\alpha$ = 128, and dropout 0.05, applied to
\texttt{q\_proj}, \texttt{k\_proj}, \texttt{v\_proj},
\texttt{o\_proj}, \texttt{gate\_proj}, \texttt{up\_proj},
and \texttt{down\_proj}.
We use AdamW with learning rate $5\times10^{-6}$, weight decay $0.01$,
gradient accumulation over 4 steps, and gradient clipping at 1.0.
Gradient checkpointing and FP16 mixed-precision training are enabled.
In Eq.~\ref{eq:calibrator_objective},
$\lambda_{\mathrm{list}}$ = 1.0 and $\lambda_{\mathrm{margin}}$ = 0.5;
the margin in Eq.~\ref{eq:verifier_ranking_loss} is $m$ = 0.5.

\textbf{Stage 4: Gate.}
L-BFGS-B optimizes the gate parameters subject to $w_z,w_s\geq0$.
No additional regularization or absolute-support feature is used.

\begin{table}[t]
\centering
\caption{\textbf{Training-data composition for the four stages.}}
\label{tab:training_partition}
\small
\setlength{\tabcolsep}{2pt}
\renewcommand{\arraystretch}{1.10}
\begin{tabular}{@{}
    p{0.23\linewidth}
    p{0.07\linewidth}
    p{0.66\linewidth}@{}}
\toprule
\textbf{Stage}
& \textbf{Size}
& \textbf{Data Construction} \\
\midrule

Visual Anchor Selector
& 6K
& Difficulty-balanced sampling:
45\% Top-1 preserve (global Top-1 hits);
15\% Rank-1 rescue (global Top-1 misses recovered by at least one anchor);
40\% harder cases (neither global retrieval nor any anchor ranks the
gold document first). \\

Multi-Anchor Scorer
& 28K
& Entity-balanced sampling over 3,500 gold entities, averaging 8 questions
per entity with a maximum of 12. Candidate groups are generated by
the frozen selector. \\

VLM Calibrator
& 6K
& Independent samples processed by the frozen front-end to construct
Top-$\text{K}_{\mathrm{CA}}=6$ candidate groups. \\

Gate
& 1K
& Disjoint from the VLM Calibrator subset. Candidate groups are constructed
as above, retaining only those containing the gold document. \\

\bottomrule
\end{tabular}
\end{table}

\begin{table}[t]
\centering
\caption{\textbf{Architecture of the Visual Anchor Selector.}
The selector scores 64 candidate anchors from 256 high-level patch
tokens of dimension 4096. $B$ denotes batch size.
The frozen vision encoder is excluded from the parameter count.}
\label{tab:selector_architecture}
\small
\setlength{\tabcolsep}{3.5pt}
\renewcommand{\arraystretch}{1.05}
\resizebox{\linewidth}{!}{%
\begin{tabular}{@{}llcr@{}}
\toprule
\textbf{Component}
& \textbf{Operation}
& \textbf{Input $\rightarrow$ Output}
& \textbf{Params.} \\
\midrule

Patch projection 1
& Linear + LN + GELU + Dropout
& $4096\rightarrow2048$
& 8,394,752 \\

Patch projection 2
& Linear + LN + GELU + Dropout
& $2048\rightarrow1024$
& 2,100,224 \\

Patch projection 3
& Linear + LN + GELU + Dropout
& $1024\rightarrow512$
& 525,824 \\

Anchor extraction
& 64 spatial $3\times3$ token groups
& $[B,256,512]\rightarrow[64B,512,3,3]$
& 0 \\

Spatial scorer 1
& $1\times1$ Conv + GN + GELU
& $512\rightarrow256$
& 131,840 \\

Spatial scorer 2
& $3\times3$ Conv + GN + GELU + residual
& $256\rightarrow256$
& 590,592 \\

Spatial scorer 3
& $1\times1$ Conv + GN + GELU
& $256\rightarrow64$
& 16,576 \\

Spatial pooling
& $3\times3$ mean pooling
& $[64B,64,3,3]\rightarrow[64B,64]$
& 0 \\

Score head 1
& Linear + GELU + Dropout
& $64\rightarrow32$
& 2,080 \\

Score head 2
& Linear
& $32\rightarrow1$
& 33 \\

\midrule
\textbf{Total}
& &
& \textbf{11,761,921} \\
\bottomrule
\end{tabular}%
}
\end{table}

\begin{table}[t]
\centering
\caption{\textbf{Architecture of the Multi-Anchor Scorer.}
The scorer processes eight anchor-conditioned queries.
Query and knowledge-base image embeddings are 1280-dimensional.
$G$ denotes the number of candidate documents.}
\label{tab:multi_anchor_architecture}
\small
\setlength{\tabcolsep}{3.2pt}
\renewcommand{\arraystretch}{1.05}
\resizebox{\linewidth}{!}{%
\begin{tabular}{@{}llcr@{}}
\toprule
\textbf{Component}
& \textbf{Operation}
& \textbf{Input $\rightarrow$ Output}
& \textbf{Params.} \\
\midrule

Pairwise interaction
& Concatenate $q\odot e,\ |q-e|,\ q,\ e$
& $[G,8,4\times1280]\rightarrow[G,8,5120]$
& 0 \\

Interaction encoder
& Linear, no bias
& $5120\rightarrow64$
& 327,680 \\

Retrieval-feature encoder ($x_{i,v}$)
& Linear
& $5\rightarrow64$
& 384 \\

Feature normalization
& LN
& $[G,8,64]\rightarrow[G,8,64]$
& 128 \\

Anchor interaction ($\times2$)
& Transformer, 4 heads, FFN 128
& $[G,8,64]\rightarrow[G,8,64]$
& 66,944 \\

Attention pooling
& Linear + Softmax + weighted sum
& $[G,8,64]\rightarrow[G,64]$
& 65 \\

Anchor mean pooling
& Mean over anchors
& $[G,8,64]\rightarrow[G,64]$
& 0 \\

Anchor max pooling
& Max over anchors
& $[G,8,64]\rightarrow[G,64]$
& 0 \\

Pooling concatenation
& Attention / Mean / Max
& $3\times64\rightarrow192$
& 0 \\

Cross-anchor encoder ($\gamma_i$)
& Linear + LN + GELU
& $4\rightarrow64$
& 448 \\

Final concatenation
& Pooled + cross-anchor features
& $192+64\rightarrow256$
& 0 \\

Scorer 1
& Linear + LN + GELU + Dropout
& $256\rightarrow128$
& 33,152 \\

Scorer 2
& Linear + GELU + Dropout
& $128\rightarrow64$
& 8,256 \\

Scorer 3
& Linear
& $64\rightarrow1$
& 65 \\

\midrule
\textbf{Total}
& &
& \textbf{437,122} \\
\bottomrule
\end{tabular}%
}

\smallskip
\begin{minipage}{\linewidth}
\footnotesize
The interaction encoder implements the four block-wise projections in
Eq.~\ref{eq:multiview_interaction} through a single linear map over
concatenated features. The retrieval features $x_{i,v}$ and $\gamma_i$
are defined in Appendix~\ref{sec:xy_meaning}.
\end{minipage}
\end{table}
\section{Additional Experiments}
\subsection{Training Dynamics of the VLM Calibrator}
\label{app:calibrator_training}
\begin{figure*}[t]
\centering

% ==================== Left: Training Curve ====================
\begin{minipage}[t]{0.55\textwidth}
    \vspace{0pt}
    \centering
    \includegraphics[width=\linewidth]{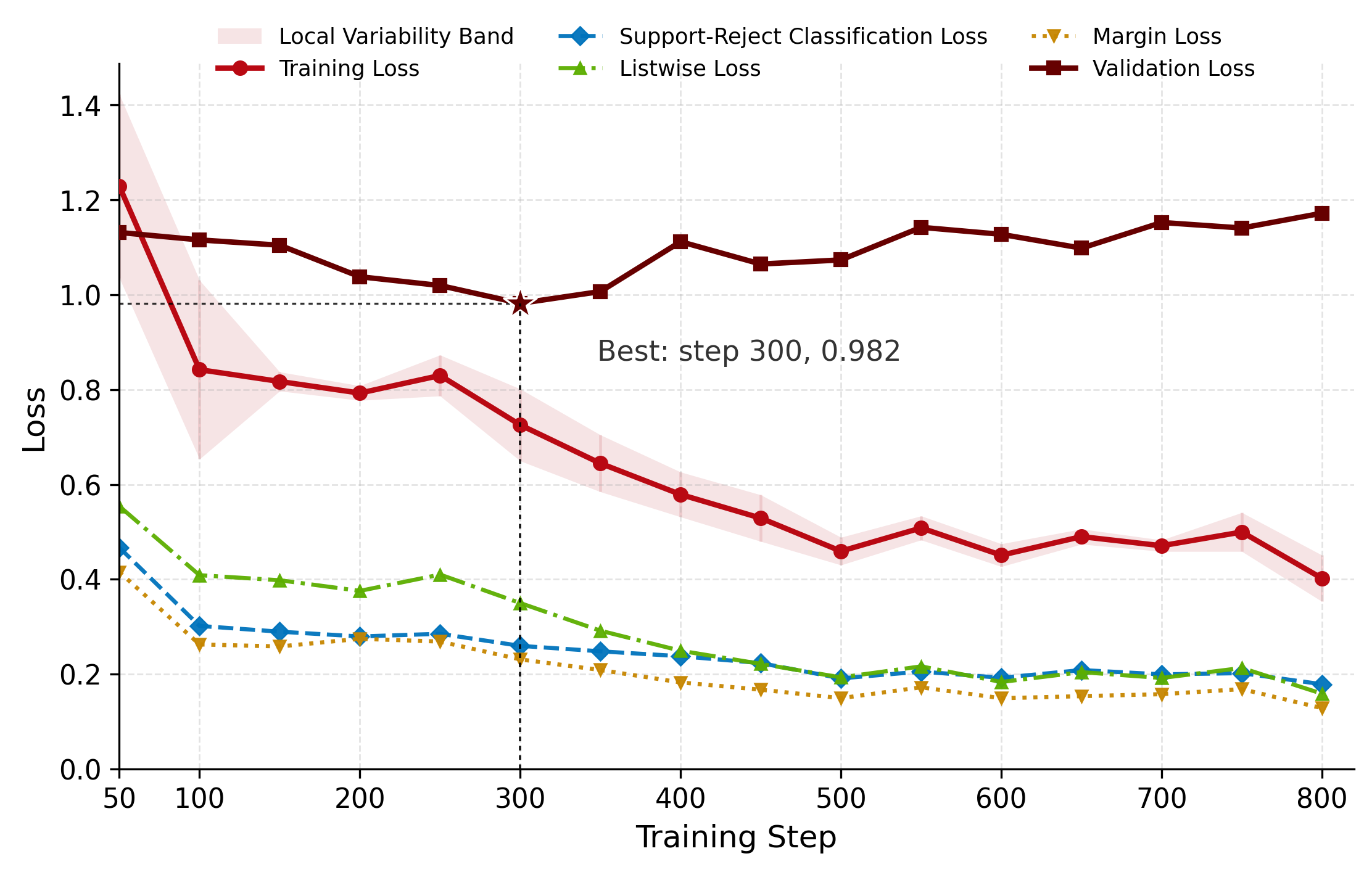}
    \captionof{figure}{\textbf{Training dynamics of the VLM calibrator.}}
    \label{fig:calibrator_training}
\end{minipage}
\hfill
% ==================== Right: Efficiency Table ====================
\begin{minipage}[t]{0.43\textwidth}
    \vspace{0pt}
    \centering
    \captionof{table}{\textbf{Inference efficiency comparison.}
    Latency is reported in seconds per sample.}
    \label{tab:efficiency}

    \small
    \setlength{\tabcolsep}{4pt}
    \renewcommand{\arraystretch}{1.08}

    \resizebox{\linewidth}{!}{%
    \begin{tabular}{lcccc}
    \toprule
    \textbf{Method}
    & \textbf{GPU}
    & \textbf{Pre-Generation}
    & \textbf{Generation}
    & \textbf{Total} \\
    \midrule

    \textbf{VAR}
    & A800
    & \textbf{1.32}
    & \textbf{0.29}
    & \textbf{1.61} \\

    OMGM
    & L40
    & 2.16
    & 0.39
    & 2.55 \\

    QKVQA
    & L40
    & 2.39
    & 0.38
    & 2.77 \\

    Wiki-PRF
    & A800
    & 7.90
    & 0.74
    & 8.77$^{\dagger}$ \\

    CC-VQA
    & A800
    & 4.99
    & 3.95
    & 8.94 \\

    \midrule

    Region-R1
    & A6000
    & 2.61$^{\ddagger}$
    & --
    & -- \\

    \bottomrule
    \end{tabular}%
    }

    \vspace{3pt}
    \begin{minipage}{0.98\linewidth}
    \footnotesize
    $^{\dagger}$The reported total is 8.77\,s, while the listed stages sum to
    8.64\,s.
    $^{\ddagger}$Bounding-box generation and cropping only.
    ``--'' denotes unavailable timing.
    \end{minipage}
\end{minipage}

\end{figure*}

Figure~\ref{fig:calibrator_training} presents the optimization dynamics of the
VLM calibrator. The overall training loss decreases steadily, and the
support--reject classification, listwise, and margin losses exhibit similar
downward trends. This behavior indicates stable joint optimization of candidate
discrimination and relative visual-support estimation. The validation loss
reaches its minimum value of 0.982 at step~300 and increases thereafter, while
the training loss continues to decrease. This divergence suggests the onset of
overfitting. We therefore select the checkpoint at step~300 for subsequent
evaluation. 
\subsection{Inference Time}
Table~\ref{tab:efficiency} compares the inference latency of VAR with
representative KB-VQA methods~\citep{omgm,qkvqa,wikiprf,ccvqa,regionr1}.
OMGM and QKVQA introduce additional retrieval, reranking, and candidate
filtering stages, while Wiki-PRF and CC-VQA further rely on costly visual
processing or reasoning modules.
Region-R1 reports 2.61\,s for bounding-box generation and region cropping
alone, rather than the complete pipeline.

VAR requires 1.61\,s per sample, including 1.32\,s before answer generation.
Its visual-anchor mining reuses high-level features from the frozen vision
encoder and preserves the original knowledge-base index, while
description-grounded calibration is restricted to a small candidate set.
This avoids repeated visual encoding and large-scale knowledge processing,
keeping the additional online computation lightweight.
Since hardware and timing protocols differ across methods, these results
should be interpreted as practical latency references rather than a strictly
controlled speed comparison.

\subsection{Analysis of Anchor-Conditioned Replay Depth.}
We conduct an Oracle study on 2K InfoSeek samples to investigate how the
intervention depth of Visual Anchors affects their retrieval potential.
As in our main method, we apply the same anchor mechanism to patch tokens cached from different
depths of the 32-block EVA-CLIP vision encoder.
These tokens come from the natural forward pass and retain the interactions
accumulated up to the corresponding layer.
The anchor changes how the CLS token accesses these cached states, after which
the CLS representation is updated through the remaining frozen Transformer
blocks.

\begin{table}[t]
\centering
\caption{\textbf{Analysis of anchor-conditioned replay depth.}
Oracle Best-of-64 R@1 measures whether any of the 64 spatial supports can
produce a Rank-1 retrieval result when the anchor intervention is initiated at
different encoder depths.}
\label{tab:anchor_replay_depth}
\small
\setlength{\tabcolsep}{5.5pt}
\renewcommand{\arraystretch}{1.08}

\begin{tabular}{lccc}
\toprule
\textbf{Intervention Position}
& \textbf{Remaining Blocks}
& \textbf{Oracle R@1}
& \textbf{Replay Latency (ms)} \\
\midrule
After Block 1  & 31 & 68.40 & 303.45 $\pm$ 81.94 \\
After Block 4  & 28 & 68.35 & 243.65 $\pm$ 5.73 \\
After Block 8  & 24 & 68.45 & 207.68 $\pm$ 1.56 \\
After Block 12 & 20 & 68.60 & 173.38 $\pm$ 0.87 \\
After Block 16 & 16 & 68.65 & 138.78 $\pm$ 0.72 \\
\textbf{After Block 20} & 12 & \textbf{68.75} & 104.19 $\pm$ 0.59 \\
After Block 24 & 8  & 68.65 & 69.56 $\pm$ 0.45 \\
After Block 28 (ours) & 4  & 68.25 & 34.99 $\pm$ 0.28 \\
After Block 30
                & 2
                & 66.15
                & 17.71 $\pm$ 0.15\\
After Block 31 & 1 & 59.30 & 9.30 $\pm$ 3.39 \\
\bottomrule
\end{tabular}
\end{table}

As shown in Table~\ref{tab:anchor_replay_depth}, Oracle Best-of-64 R@1 remains
remarkably stable from After Block 1 through After Block 28, varying only from
68.25 to 68.75.
This consistency also holds at the sample level: After Block 1 and After
Block 20 agree on the Rank-1 hit status for 99.25\% of the samples, and
99.93\% of their jointly successful cases share at least one Rank-1 spatial
window.
These results suggest that the spatial supports associated with
retrieval-relevant evidence remain highly stable across a broad range of
depths.

Importantly, this does not imply that early-layer tokens already constitute
complete semantic Visual Anchors.
Instead, earlier intervention leaves more frozen Transformer blocks through which the
focused CLS can repeatedly aggregate and reorganize increasingly high-level
semantic evidence from the cached natural-forward patch states.
Thus, early intervention mainly provides more opportunities for evidence
integration before forming the final retrieval representation.

This interpretation is further supported near the end of the encoder.
Oracle R@1 decreases from 68.25 after Block 28 to 66.15 after Block 30, and
then sharply to 59.30 after Block 31.
Therefore, identifying a useful spatial support is not sufficient by itself;
adequate remaining depth is still required to integrate the selected evidence
into a global representation compatible with the pretrained retrieval space.
The remaining Transformer blocks thus provide
\textbf{evidence reassembly capacity} after the spatial intervention.

This additional capacity, however, comes with rapidly increasing computation.
Replay after Block 20 requires 104.19\,ms under the same 64-window protocol,
whereas replay after Block 28 requires only 34.99\,ms.
We therefore choose Block 28 as a lightweight operating point: the visual
representation has already undergone extensive global contextualization, while
only the final 4 Transformer blocks need to be replayed.
This reduces both inference-time overhead and training-time re-encoding cost
while retaining substantial retrieval potential.

\subsection{The Nature of Visual Anchors: Evidence Reorganization within a Shared Semantic Space}
The analysis of anchor-conditioned replay depth also provides insight into the
nature of Visual Anchors. Rather than merely modifying an attention map, Visual Anchors perform
\textbf{internal visual evidence reorganization}: they revisit high-level
representations already encoded by the vision encoder, identify evidence
relevant to the current task, and recompose it through a frozen replay
path. This reconstruction remains within the pretrained semantic space, allowing the resulting representation to emphasize a different subset of
evidence while remaining compatible and directly comparable with the original global representation.

This perspective motivates a broader interpretation:
\textbf{same knowledge, different tasks, different evidence routes}.
An intuitive analogy is learning, taking notes, and then sitting an
examination.
An examination determines which parts of one's knowledge need to be expressed
in the final answer, but the answer itself does not exhaust everything that
was learned or recorded in the notes.
For example, a high-school mathematics olympiad and a university mathematics
final examination may both involve overlapping knowledge of calculus, yet
emphasize different concepts and require different reasoning patterns.
When the task changes, it may therefore be unnecessary to relearn the
underlying material. Instead, one can merely revisit the same notes, retrieve a different subset of
relevant knowledge, and reorganize it into a new answer.

From a broader perspective, this suggests a research direction beyond the KB-VQA setting.
A pretrained model may already encode useful evidence for multiple downstream
tasks, even when such evidence is not explicitly emphasized by its default
output interface. Future models could therefore learn not only how to encode information, but also how to recognize what they have already encoded and autonomously construct different evidence routes according to new task demands.
Such a mechanism would allow a shared pretrained representation to support
different tasks by selectively reorganizing existing internal evidence,
rather than repeatedly relearning the underlying input.

\subsection{Ablation on Q-Former Fusion Weight}
\label{app:qformer_weight}
\begin{figure*}[t]
\centering

\makebox[\textwidth][c]{%
% ==================== Left: Q-Former Ablation ====================
\begin{minipage}[t]{0.63\textwidth}
    \vspace{0pt}
    \centering

    \includegraphics[width=\linewidth]{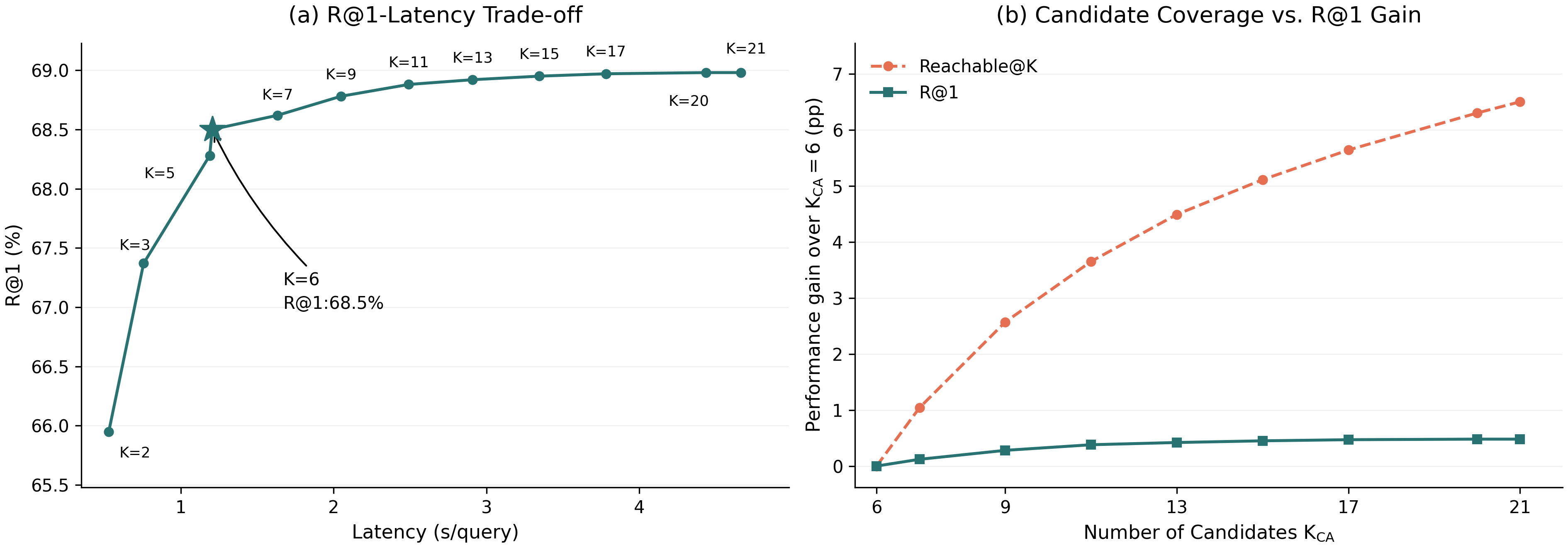}

    \captionof{figure}{\textbf{Ablation on the calibration candidate depth
    $\text{K}_{\mathrm{CA}}$.}
    (a) Final R@1 versus calibration latency under different candidate depths.
    (b) Additional candidate coverage and the corresponding R@1 gain relative to
    $\text{K}_{\mathrm{CA}}=6$.}
    \label{fig:calibration_candidate_depth}

\end{minipage}%
\hspace{0.02\textwidth}%
% ==================== Right: Candidate Depth Ablation ====================
\begin{minipage}[t]{0.35\textwidth}
    \vspace{0pt}
    \centering

    \captionof{table}{\textbf{Ablation on the EchoSight Q-Former fusion weight
    $\alpha$ on InfoSeek.}}
    \label{tab:qformer_weight}

    \small
    \setlength{\tabcolsep}{5pt}
    \renewcommand{\arraystretch}{1.05}

    \resizebox{\linewidth}{!}{%
    \begin{tabular}{ccccc}
    \toprule
    $\boldsymbol{\alpha}$
    & \textbf{R@1}
    & \textbf{R@5}
    & \textbf{R@10}
    & \textbf{R@20} \\
    \midrule
    0.00 & 58.4 & 78.7 & 82.9 & 86.4 \\
    0.25 & 60.6 & 80.1 & 83.9 & 87.2 \\
    \textbf{0.50} & \textbf{61.2} & \textbf{80.7} & \textbf{84.4} & \textbf{87.5} \\
    0.75 & 53.9 & 77.2 & 82.4 & 86.7 \\
    1.00 & 17.1 & 46.8 & 62.3 & 77.4 \\
    \bottomrule
    \end{tabular}%
    }

\end{minipage}%
}

\end{figure*}

We further study the fusion weight of the EchoSight Q-Former score.
As shown in Table~\ref{tab:qformer_weight}, adding Q-Former evidence improves
R@1 from 58.4 at $\alpha$ = 0 to 61.2 at $\alpha$ = 0.5. This improvement may arise from the complementary information captured by the
two signals: VAM emphasizes fine-grained visual evidence within the vision
encoder, whereas the Q-Former additionally aligns visual representations with
section-level text. Notably, the fused score outperforms either signal used in isolation, indicating that the two components capture complementary retrieval evidence rather than redundant cues. Performance drops as either source becomes dominant, with the largest degradation observed when relying solely on the Q-Former score. These results support a balanced fusion, and we therefore set $\alpha$ = 0.5 for all experiments.

\subsection{Ablation on the calibration candidate depth $\text{K}_\mathrm{CA}$}
\label{app:kca_ablation}
Figure~\ref{fig:calibration_candidate_depth} studies the number of candidate
documents sent to the calibrator.
Increasing $\text{K}_{\mathrm{CA}}$ initially brings clear gains: from 5 to 6 candidates,
R@1 improves from 68.10 to 68.47, while latency increases only marginally from
1.19\,s to 1.21\,s.
Beyond this point, however, the return rapidly diminishes.
When $\text{K}_{\mathrm{CA}}$ increases from 6 to 21, Reachable@K rises substantially
from 81.23 to 87.73, whereas final R@1 improves by only 0.48 points
(68.47$\rightarrow$68.95), with latency increasing from 1.21\,s to 4.67\,s.
This growing gap between candidate coverage and realized Top-1 gain indicates
that candidate availability is no longer the main bottleneck once a moderate
candidate set is reached.
We therefore set $\text{K}_{\mathrm{CA}}$ = 6, consisting of the original Top-1 document
and five challengers, as the default accuracy--efficiency trade-off.
\clearpage
\section{Qualitative Results}

\vspace*{\fill}

\begin{center}
\begin{minipage}{\textwidth}
    \centering
    \includegraphics[
        width=\textwidth,
        height=0.70\textheight,
        keepaspectratio
    ]{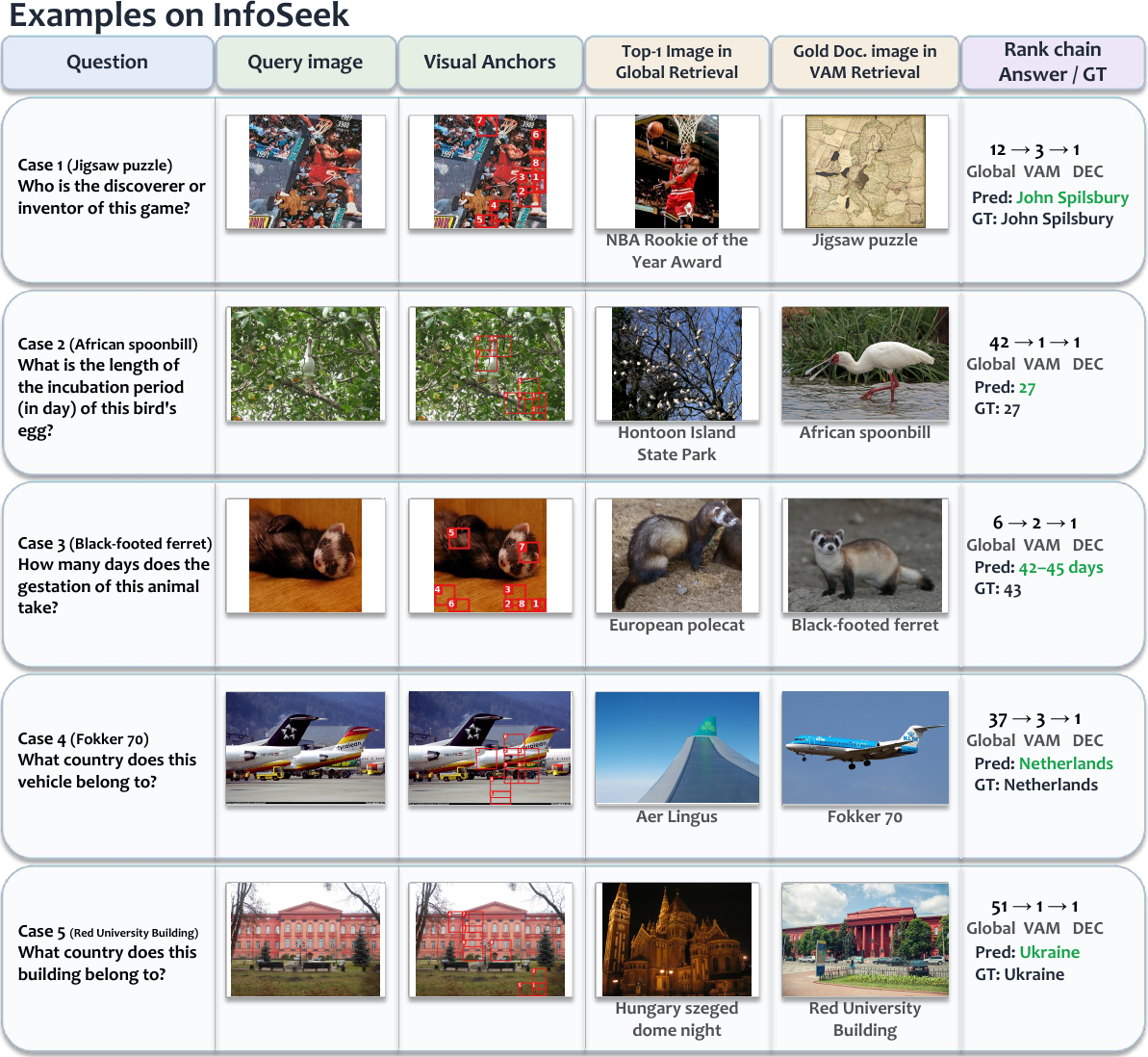}
    \captionof{figure}{\textbf{Qualitative examples on InfoSeek.}
    Each row shows the question, query image, selected visual anchors,
    the Top-1 image from global retrieval, the knowledge-base image associated
    with the gold document, its rank progression through VAM and DEC,
    and the final prediction together with the ground-truth answer.}
    \label{fig:qualitative_infoseek}
\end{minipage}
\end{center}

\vspace*{\fill}
\clearpage

\vspace*{\fill}

\begin{center}
\begin{minipage}{\textwidth}
    \centering
    \includegraphics[
        width=\textwidth,
        height=0.76\textheight,
        keepaspectratio
    ]{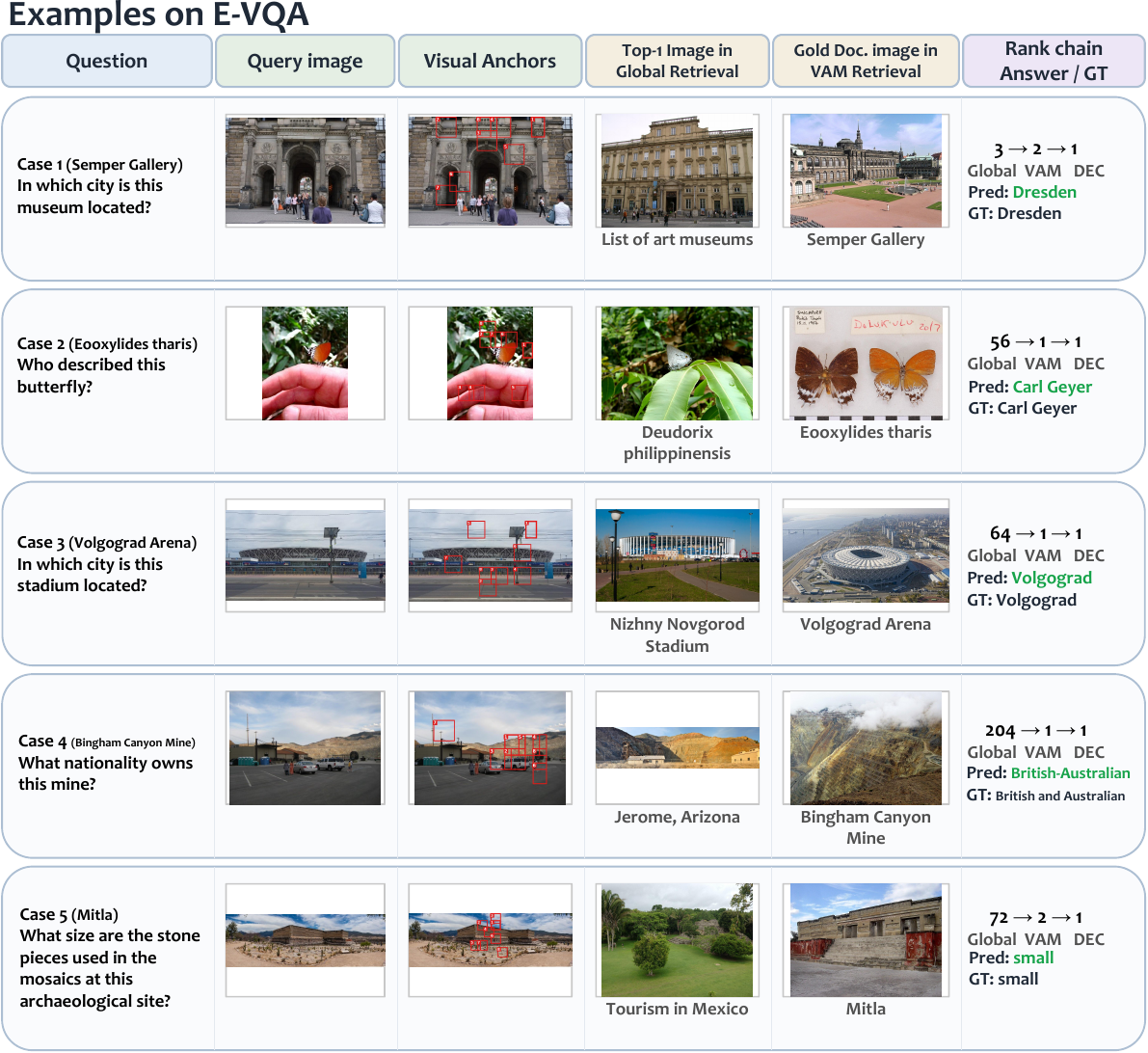}
    \captionof{figure}{\textbf{Qualitative examples on E-VQA.}
    Each row shows the question, query image, selected visual anchors,
    the Top-1 image from global retrieval, the knowledge-base image associated
    with the gold document, its rank progression through VAM and DEC,
    and the final prediction together with the ground-truth answer.}
    \label{fig:qualitative_evqa}
\end{minipage}
\end{center}

\vspace*{\fill}
\clearpage

\vspace*{\fill}

\begin{center}
\begin{minipage}{\textwidth}
    \centering
    \includegraphics[
        width=\textwidth,
        height=0.95\textheight,
        keepaspectratio
    ]{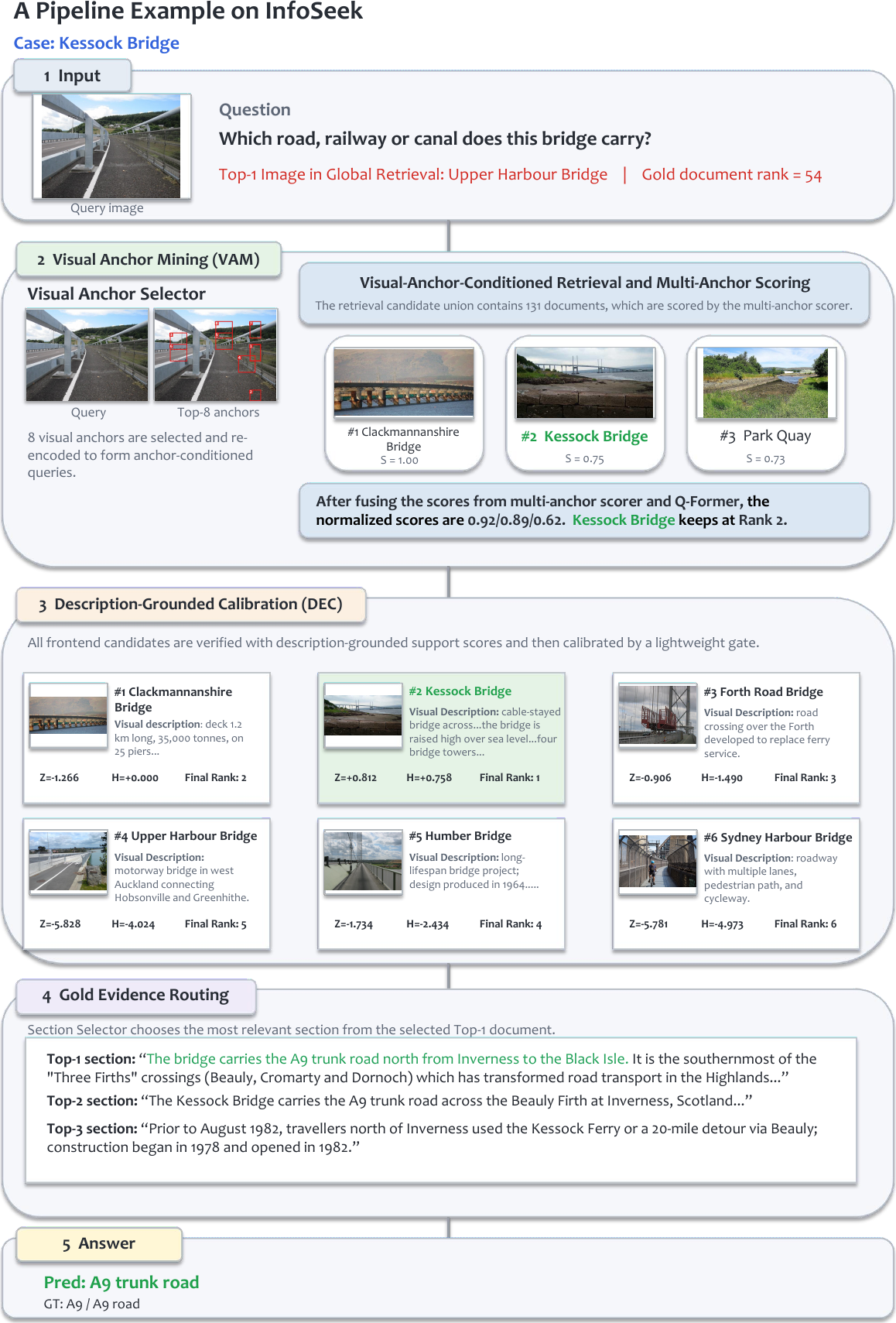}
    \captionof{figure}{\textbf{End-to-end VAR pipeline visualization on InfoSeek.}}
    \label{fig:pipeline_infoseek}
\end{minipage}
\end{center}

\vspace*{\fill}
\clearpage

\vspace*{\fill}

\begin{center}
\begin{minipage}{\textwidth}
    \centering
    \includegraphics[
        width=\textwidth,
        height=0.95\textheight,
        keepaspectratio
    ]{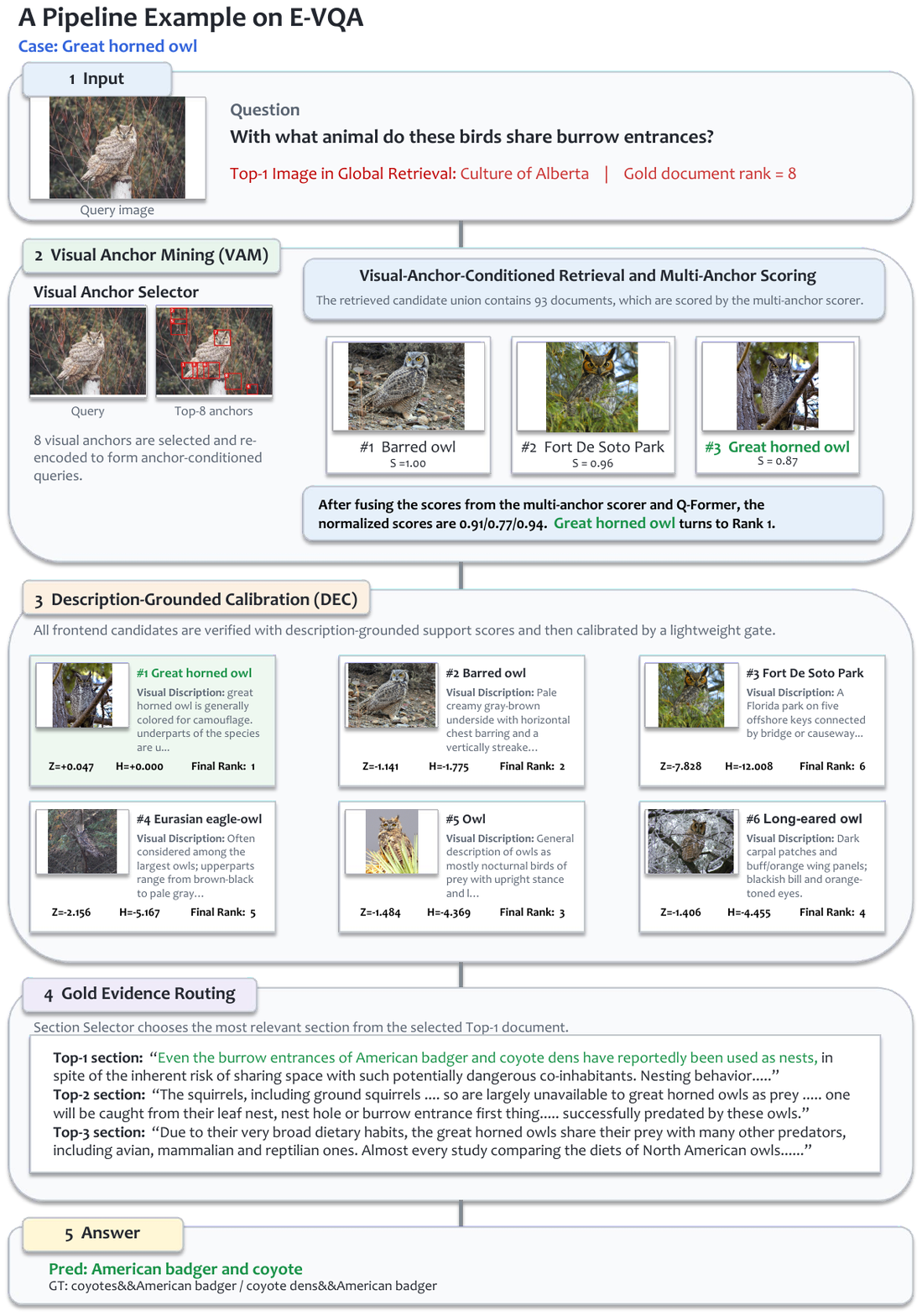}
    \captionof{figure}{\textbf{End-to-end VAR pipeline visualization on E-VQA.}}
    \label{fig:pipeline_evqa}
\end{minipage}
\end{center}

\vspace*{\fill}
\clearpage

\end{document}